%% file: yuanbao.tex
\documentclass{article}
\usepackage{uxbench}

\usepackage[utf8]{inputenc}
\usepackage[T1]{fontenc}
\usepackage{amsmath,amssymb}
\usepackage{graphicx}
\usepackage{booktabs}
\usepackage{multirow}
\usepackage{array}
\usepackage{enumitem}
\usepackage{xcolor}
\usepackage{url}
\usepackage{xurl}
\usepackage{caption}
\usepackage{microtype}
\usepackage{hyperref}

\title{RespExBench: From User Behavior to Response Experience Evaluation}

\author{
\bfseries Yuanbao Team, Tencent
\thanks{Author contributions listed at the end of the paper (\S \ref{sec: author list}).}
\thanks{Correspondence to: jingchengxie0131@gmail.com, liuxiaoyuu66@gmail.com.}
}

\begin{document}

\maketitle

\begin{abstract}
Evaluations of large language models primarily measure correctness and task completion, with limited coverage of how users experience their responses.
In everyday deployment, however, response experience directly shapes reading efficiency, user trust, and long-term retention.
We introduce \textbf{RespExBench} (\textbf{Resp}onse \textbf{Ex}perience \textbf{Bench}mark), a benchmark for response experience grounded in Chinese-language online interactions across presentation, content organization, interaction strategy, and affective response.
Through within-scenario behavioral analysis, online side-by-side (SBS) pairwise confirmation, and expert revision, we define a scenario-adaptive reference ideal state and 14 executable rubric criteria.
To connect these criteria to holistic preference alignment and RL, 93 expert annotators produced over 80,000 raw preference pairs over six weeks to build a generated-response benchmark, held-out evaluator test sets, and training data for \emph{Style RM}, an open-source in-domain proxy reward model.
Model comparisons expose strong dimensional trade-offs between presentation and interaction strategy, so four-dimension and criterion-level profiles reveal gaps in logical progression, unnecessary follow-up, and list construction that any single scalar rank can mask.
On five-expert human consensus under our four-dimension schema, the structured \emph{Rubric} protocol adds +13.1 points of strict agreement over raw prompting on the same backbone (65.4\% versus 52.3\%), while \emph{Style RM} reaches 70.9\%.
In GRPO alignment of HY3-295B-A30B (256 GPUs over six days), Style RM lifts the paired Rubric win rate by 9.77 percentage points without significantly changing plain-text length or lowering mean basic task quality.
\end{abstract}

\input{sec/1_intro}
\input{sec/4_rel}
\input{sec/2_behav}
\input{sec/3_bench}
\input{sec/5_exp}
\input{sec/6_limit}

\section*{Full Author List}
\label{sec: author list}
Jingcheng Xie$^\dagger$, Xiaoyu Liu$^\dagger$, Hongzhan Chen, Yaozong Shen, Linjie Mu, Haosheng Zou, Yiqing Cai, Roark Xu, Xueyi Zhang,  Jeff Chen (project leader)

\bibliography{references}
\bibliographystyle{uxbench}

\clearpage
\appendix
\input{sec/7_sup}

\end{document}

%% file: sec/1_intro.tex
\section{Introduction}
\label{sec:introduction}

\begin{figure*}[t]
    \centering
    \includegraphics[width=\textwidth]{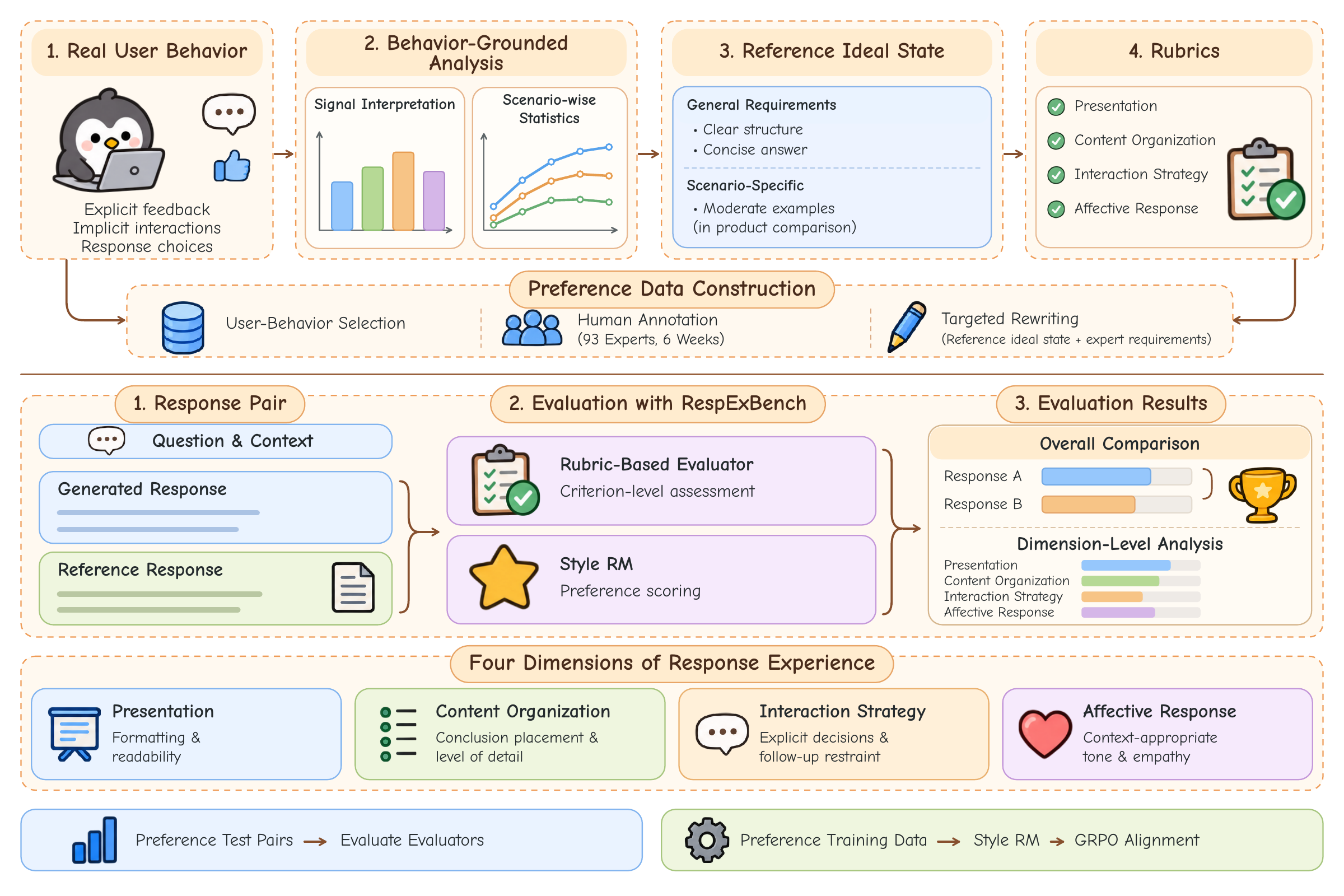}
    \caption{Overview of RespExBench. Within-scenario behavioral analysis, online side-by-side (SBS) pairwise confirmation, and expert revision produce a reference ideal state and executable rubric criteria, while user choices, five-expert annotation, and targeted rewriting supply preference data. RespExBench provides three core components: (1) a generated-response benchmark evaluated against fixed same-question references via \emph{Rubric} (with \emph{Style RM} as a supplementary reference) for overall and four-dimension diagnosis, (2) held-out preference sets for testing reward models, rubric evaluators, and LLM judges, and (3) an open-source \emph{Style RM} trained on separate preference pairs for downstream GRPO alignment. All plotted values are schematic.}
    \label{fig:respexbench-overview}
\end{figure*}

Large language models are increasingly used for everyday information seeking and collaborative tasks. Conventional capability benchmarks and general LLM-as-a-Judge suites primarily measure knowledge, reasoning, and task completion \citep{zheng-etal-2023-judging,ye-etal-2024-flask,lin-etal-2024-wildbench}. Yet a largely correct answer can still be difficult to read, bury its main point, ask an unnecessary follow-up question, or respond inappropriately to the user's emotions \citep{zhang-etal-2024-clamber,chen-etal-2024-emotionqueen}. In real-world assistant deployments \citep{xie-etal-2026-eiwr}, these experiential flaws directly affect reading efficiency, user trust, and long-term retention. Response experience is therefore central to practical utility alongside factual accuracy. We use \emph{response experience} to refer to the user experience of LLM responses across four dimensions: presentation, content organization, interaction strategy (such as explicit decision support and restraint from unnecessary follow-ups), and affective response. How can we evaluate these aspects of a response using evidence of user preferences?

Real user behavior offers a natural source of evidence, yet turning it into an evaluation standard faces two obstacles. First, online signals are noisy and coarse-grained \citep{liu-etal-2025-user-feedback,wang-etal-2026-implicitrm,chang-etal-2026-mouse}: explicit votes (likes and dislikes), implicit actions (copying, screenshots, and regeneration), and side-by-side choices vary widely in meaning and reliability. For instance, regeneration may signal dissatisfaction or simply a desire to explore alternatives, and whole-response feedback never identifies whether layout, organization, or tone drove the user's reaction. Second, existing user-centered benchmarks such as UXBench \citep{hong-etal-2026-uxbench} and feedback-driven workflows such as WildFeedback \citep{shi-etal-2026-wildfeedback} focus primarily on predicting whole-response user feedback, recovery, or instance-level summaries. A key remaining need is to combine large-scale behavioral statistics with expert priors to produce scenario-adaptive, auditable criteria that specify which response traits fit each task context.

To bridge this gap, we construct a reference ideal state for response experience from large-scale online behavior. We calibrate behavioral field reliability on 200,023 diagnostic sessions (857,221 responses) and assemble a high-confidence, conflict-free analysis sample of 17,169 responses across 23 task scenarios (Appendix~\ref{app:scenario-taxonomy}). Working with product and domain experts, we describe each response over predefined feature levels across our four dimensions, compare within-scenario positive-feedback distributions to identify candidate reference levels, confirm them through online side-by-side (SBS) pairwise user choices (where real users choose between two answers to the same question), and apply expert revision to operationalize 14 executable rubric criteria.

Built around this reference ideal state and its 14 criteria, we introduce \textbf{RespExBench} (\textbf{Resp}onse \textbf{Ex}perience \textbf{Bench}mark), grounded primarily in Chinese-language online interactions (Figure~\ref{fig:respexbench-overview}). Because structured rules and learned reward models serve complementary roles, RespExBench pairs both paradigms across three assets. First, for white-box cross-model diagnosis, it provides a 476-question generated-response benchmark with shared context, fixed retrieval passages, fixed HY3-295B-A30B SFT references, and our standardized \emph{Rubric} protocol. Second, to evaluate judges themselves, it offers two question-disjoint held-out preference benchmarks: a 3,075-pair unrouted five-expert human-consensus set and a 4,996-pair four-dimension multi-source set. Third, it releases \emph{Style RM}, an open-source in-domain generative pairwise reward model (GRM).

Whereas broad rubric rules and discrete weights remain coarse for online RL, Style RM is trained on approximately 50,000 filtered pairs to learn holistic multi-dimensional trade-offs and supply continuous bidirectional rewards for Group Relative Policy Optimization (GRPO) \citep{shao-etal-2024-deepseekmath}. These preference data combine online SBS user choices, five-expert annotation (93 annotators over six weeks producing over 80,000 raw pairs without automatic rubric pseudo-labels), and targeted single-dimension rewriting (details in Section~\ref{sec:benchmark-data-construction}).

Our evaluation covers 13 generative model configurations (11 external models plus two HY3-295B-A30B checkpoints) and 11 preference evaluators (10 general-purpose models or judges plus Style RM). First, frontier models exhibit clear dimensional trade-offs (for example, GPT-5.4 excels on presentation but lags on interaction strategy, while Doubao Seed 2.1 Lite reverses this pattern), so multi-dimensional profiles reveal trade-offs that any single scalar rank can mask. Second, off-the-shelf reward models transfer weakly beyond formatting and discrete LLM judges suffer heavy order conflicts, whereas the structured Rubric protocol adds +13.1 points of strict agreement on the same backbone (65.4\% versus 52.3\%) and Style RM reaches 70.9\% on five-expert consensus. Third, using Style RM in GRPO for HY3-295B-A30B (256 GPUs over six days) lifts its paired Rubric win rate by 9.77 percentage points without significantly changing plain-text length or lowering mean basic task quality, directionally supported by blind human evaluation and live online A/B retention.

Our main contributions are as follows:
\begin{enumerate}
    \item \textbf{Behavior-grounded criterion construction.} We calibrate explicit and implicit user signals and analyze within-scenario associations across response feature levels to derive candidate reference levels. Online SBS pairwise confirmation and expert operationalization turn these candidates into 14 executable, scenario-adaptive rubric criteria.

    \item \textbf{A response-experience benchmark and open-source Style RM.} Built on this framework, RespExBench pairs a generated-response benchmark (questions, fixed references, and the auditable Rubric protocol) with held-out preference evaluation sets for reward models and LLM judges, alongside open-source Style RM weights trained on separate preference pairs.

    \item \textbf{Model diagnosis and downstream GRPO alignment.} We uncover dimensional imbalances, discrete-judge order conflicts, and rubric criterion-level weaknesses that aggregate scores conceal. Using Style RM in GRPO aligns HY3-295B-A30B effectively without significant plain-text length inflation or a drop in mean basic task quality, verified by offline diagnostics, blind human evaluation, and live online A/B testing.
\end{enumerate}

%% file: sec/4_rel.tex
\section{Related Work}
\label{sec:related-work}

\subsection{User-Centered Response Evaluation}
\label{sec:related-work-ux-benchmarks}

Pairwise judgments and LLM judges are widely used to compare conversational models. FLASK and WildBench provide finer-grained evaluation through skills and task-specific checklists \citep{zheng-etal-2023-judging,ye-etal-2024-flask,lin-etal-2024-wildbench}. UXBench is the closest user-centered benchmark, using feedback from a Chinese AI assistant for UX Judge, UX Eval, and UX Recovery \citep{hong-etal-2026-uxbench}. Its central target is binary user feedback, and generation evaluation reports the proportion of responses predicted to receive positive feedback. Because raw user feedback is noisy and does not identify which response traits drive satisfaction, RespExBench moves beyond binary feedback prediction by combining statistical behavioral analysis, expert priors, and large-scale five-expert annotation to construct 14 observable, scenario-adaptive rubric criteria across four experience dimensions. Its primary generation task reports overall comparisons and criterion compliance across these four dimensions, while a separate preference task tests evaluators directly. Benchmarks dedicated to clarification and empathy examine particular parts of this scope \citep{zhang-etal-2024-clamber,chen-etal-2024-emotionqueen}. Our interaction and affective criteria assess their appropriateness alongside presentation and content organization.

\subsection{Learning Preferences from User Feedback}
\label{sec:related-work-user-feedback}

Feedback from human-LLM conversations can inform preference learning, although it is a noisy supervision source \citep{liu-etal-2025-user-feedback}. WildFeedback identifies satisfaction and dissatisfaction in conversational turns, summarizes user preferences, and uses these summaries for response generation and instance-level checklist evaluation \citep{shi-etal-2026-wildfeedback}. WildReward extracts ordinal feedback labels from WildChat and trains reward models directly on those labels, with analyses of calibration and downstream DPO \citep{peng-etal-2026-wildreward}.

Our construction focuses on scenario-level references for descriptive response features, rather than instance-level preference summaries or ordinal feedback prediction. Implicit actions such as copying, screenshots, and regeneration are conditioned on reading exposure, and the absence of explicit praise does not imply dissatisfaction \citep{liu-etal-2025-user-feedback,wang-etal-2026-implicitrm,chang-etal-2026-mouse}. We therefore combine anchor-based lift with exposure-duration filtering before labeling responses, and verify model-extracted semantic features through online SBS pairwise confirmation and expert revision. Combined with work on personalized rubric learning \citep{qiu-etal-2026-parl}, RespExBench uses aggregated behavioral evidence to construct a common scenario-aware evaluation framework within its observed setting.

\subsection{Rubric Evaluation and Reward Models}
\label{sec:related-work-rubrics-reward-models}

G-Eval and Prometheus use explicit rubrics to assess responses, while RubricBench examines alignment between model-generated rubrics and human standards \citep{liu-etal-2023-geval,kim-etal-2024-prometheus,kim-etal-2024-prometheus-2,zhou-etal-2026-rubricbench}. Multi-objective reward models such as ArmoRM decompose preferences into interpretable attributes \citep{wang-etal-2024-armorm}, while RewardBench, RM-Bench, M-RewardBench, and RewardBench 2 evaluate reward models across general, stylistic, and multilingual preference comparisons \citep{lambert-etal-2025-rewardbench,liu-etal-2025-rmb,gureja-etal-2025-rewardbench,malik-etal-2026-rewardbench2}. Automatic evaluators and RLHF policies are also known to exhibit length bias when verbosity correlates with perceived helpfulness \citep{singhal-etal-2024-long,dubois-etal-2024-length}. RespExBench connects both lines of work with explicit role separation: its white-box Rubric protocol supports auditable cross-model diagnosis and preference-data production, while its generative pairwise reward model (Style RM) follows the RLHF paradigm by learning holistic human and user preferences for continuous online GRPO alignment \citep{shao-etal-2024-deepseekmath,chen-etal-2026-hybrid-opd}, paired with explicit plain-text length diagnostics.

%% file: sec/2_behav.tex
\section{Behavior-Grounded Construction}
\label{sec:behavior-grounded-construction}

\begin{figure*}[t]
    \centering
    \includegraphics[width=\textwidth]{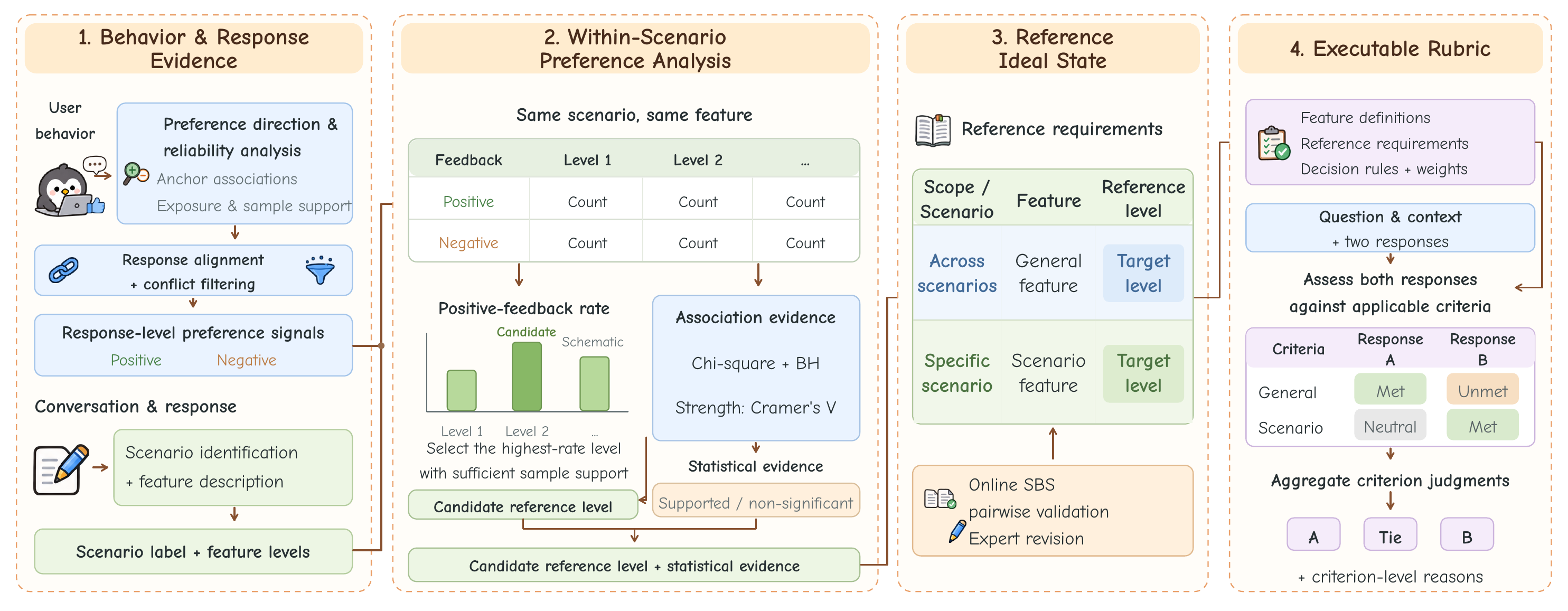}
    \caption{From behavioral evidence to executable evaluation criteria. Preference direction and reliability analysis followed by response alignment and conflict filtering produces response-level preference signals, while response descriptions provide scenario labels and feature levels. Within each scenario, positive-feedback rates identify candidate reference levels with sufficient sample support, characterized by chi-squared tests, BH correction, and Cram\'er's \(V\). Online SBS pairwise confirmation and expert revision form a reference ideal state, translated into 14 observable rubric criteria for bidirectional pairwise evaluation. Charts and criterion states are schematic.}
    \label{fig:behavior-grounded-method}
\end{figure*}

Turning whole-response user feedback into reusable evaluation criteria requires three steps (Figure~\ref{fig:behavior-grounded-method}): (1) calibrating explicit and implicit user signals into response-level labels, (2) mining scenario-specific candidate directions from behavioral associations and refining them via online side-by-side (SBS) pairwise confirmation and expert revision into a reference ideal state, and (3) operationalizing those requirements into 14 executable rubric criteria.

\subsection{Describing Response Characteristics}
\label{sec:response-experience-description}

We represent each response \(r\) under context \(x\) and scenario \(s\) as \(\phi(x,r)=\{l_a\}_{a\in\mathcal A}\) over observable descriptive features across 23 task scenarios (such as product comparison, concept explanation, and legal consultation, with the complete 23-scenario taxonomy in Appendix~\ref{app:scenario-taxonomy}). Each feature \(a \in \mathcal A\) is discretized into two to four predefined levels \(l_a\), for example plain prose, mixed, or multi-section for structure degree, upfront, mixed, or buried for conclusion placement, and low, moderate, or high for redundancy:
\begin{itemize}
    \item \textbf{Presentation:} structure degree, paragraph and list granularity, initial-screen information density, and emoji tone.
    \item \textbf{Content organization:} conclusion placement, answer completeness, redundancy, example use (none, moderate, or extensive), and detail/elaboration level.
    \item \textbf{Interaction strategy:} proactivity, uncertainty expression, and cautionary disclaimers.
    \item \textbf{Affective response:} professionalism, warmth, and conversational style.
\end{itemize}
Structural traits (structure degree and paragraph or list granularity) are computed programmatically. Semantic traits (redundancy, completeness, proactivity, and tone) are labeled by DeepSeek V4.1 under fixed definitions (reaching 85.3\% agreement with human audit), with substring matching verifying stylistic expressions such as warmth and conversational tone.

\subsection{Analyzing User Preference Signals}
\label{sec:user-preference-signals}

Online interactions mix explicit feedback (likes, dislikes, shares, bookmarks) with implicit behaviors (copying, text selection, screenshots, regeneration, and next-turn remarks). Because implicit actions can be ambiguous (for example, regeneration may signal dissatisfaction or exploration), we first calibrate each candidate behavior \(b\) against explicit positive anchors \(\mathcal{E}_+\) (likes, shares, bookmarks) and explicit negative anchors \(\mathcal{E}_-\) (dislikes, session complaints). For each anchor event set \(\mathcal{E} \in \{\mathcal{E}_+, \mathcal{E}_-\}\) (indicating whether at least one anchor event in \(\mathcal{E}\) occurs on a response), we compute the response-level anchor lift:
\begin{equation}
    \operatorname{Lift}(b, \mathcal{E}) = \frac{P(b \text{ occurs} \mid \mathcal{E})}{P(b \text{ occurs})},
    \label{eq:anchor-lift}
\end{equation}
excluding \(b\) from the anchor event set \(\mathcal{E}\) when evaluating \(b\) itself. Copying, text selection, and screenshots align with positive anchors \(\mathcal{E}_+\), whereas regeneration aligns with negative anchors \(\mathcal{E}_-\).

To screen signal reliability, we draw a 200,023-session diagnostic sample (857,221 responses) and score candidate behavioral fields using a composite signal reliability score covering anchor association, positive/negative profile similarity, distinct-user diversity, reading exposure, and event volume, which groups signals into reliability Grades A through D (full reliability formula and grade thresholds in Appendix~\ref{app:behavioral-evidence}). Bookmarks, regeneration, screenshots, copying, and text selection achieve Grade A, while stopping generation receives Grade C due to sparsity.

Combining explicit feedback, Grade A implicit actions, and semantically classified next-turn user remarks (thanks/approval as positive, quality complaints/corrections as negative), we perform response alignment and conflict filtering on large-scale online interaction logs by mapping each validated signal to its target response and discarding unlabeled or conflicting-signal samples to obtain response-level preference signals. Online side-by-side (SBS) pairwise user choices are retained separately for pairwise confirmation.

\subsection{Deriving the Reference Ideal State}
\label{sec:reference-ideal-state}

\subsubsection{Within-Scenario Associations and Evidence Strength}
\label{sec:within-scenario-associations}
\label{sec:association-evidence}

Preferred response traits depend strongly on the task scenario. For each scenario \(s\) and feature \(a\), we tabulate positive and negative response counts \((O_{+,l}, O_{-,l})\) across feature levels \(l\) (with total \(N = \sum_l (O_{+,l} + O_{-,l})\)) and evaluate:
\begin{equation}
    \pi_{+,l} = \frac{O_{+,l}}{O_{+,l} + O_{-,l}}, \qquad
    V_{s,a} = \sqrt{\frac{\chi^2_{s,a}}{N}}, \qquad
    e_{+,l} = \frac{O_{+,l} - E_{+,l}}{\sqrt{E_{+,l}}}.
    \label{eq:scenario-stats}
\end{equation}
Here \(\pi_{+,l}\) is the positive-feedback rate, \(V_{s,a}\) is Cram\'er's \(V\) \citep{cramer-1946-mathematical} computed from Pearson's chi-squared statistic \(\chi^2_{s,a}\) \citep{pearson-1900-chisquared} to measure overall scenario-feature association strength, and \(e_{+,l}\) is the Pearson residual comparing observed positive counts against the independence expectation \(E_{+,l}\) (a positive residual confirms above-expected positive feedback). Within each scenario meeting the per-class testing floor (at least 10 positive and 10 negative responses), levels with minimum sample support (\(n \ge 15\)) identify exploratory candidate reference levels via \(\pi_{+,l}\), with Cram\'er's \(V\) reporting effect size and per-platform Benjamini-Hochberg (BH) adjusted \(q\)-values \citep{benjamini-hochberg-1995-fdr} testing departure from independence under multiple comparisons. Direct pairwise confirmation of level-to-level preferences is then performed separately via exact binomial tests and Wilson 95\% confidence intervals on explicit same-question SBS choices (Section~\ref{sec:reference-ideal-refinement}).

Applying these signal rules to online interaction logs yields a conflict-free analysis sample of 17,169 responses across mobile (9,921) and web (7,248). Within these samples, 106/345 mobile and 129/300 web scenario-feature pairs reach BH \(q<0.05\) (three sparse web scenarios fall below the testing floor, with cross-scenario summaries, bootstrap and length-stratified checks, and representative contingency tables in Appendix~\ref{app:behavioral-evidence}, Tables~\ref{tab:full-feature-summary} and~\ref{tab:reference-level-examples}). Two concrete patterns stand out:
\begin{itemize}
    \item \textbf{Product comparison:} candidate levels favor moderate example use (75.00\% positive feedback versus \(\approx\)60\% for none or extensive), upfront conclusions (67.07\% versus 57.34\% mixed), and low redundancy (76.39\% versus 17.22\% moderate).
    \item \textbf{Scenario-divergent elaboration and structure:} legal/policy consultation favors extensive concrete examples (30.95\% versus 20.00\% moderate and 11.13\% none, \(V=0.153\), BH \(q=2.89\times 10^{-4}\)), as do web media queries (71.17\% versus 50.93\% moderate, \(V=0.155\), BH \(q=0.017\)). In concept explanation, lighter mixed structure outperforms heavy multi-section layout on web (70.21\% versus 48.08\%, \(V=0.241\), BH \(q=5.86\times 10^{-3}\)), informing our scenario exemption in \emph{headings and sections}.
\end{itemize}

\subsubsection{Online SBS Pairwise Confirmation and Expert Refinement}
\label{sec:reference-ideal-refinement}

While single-response feedback rates offer broad within-scenario coverage using explicit votes and calibrated Grade A implicit signals, holding the user question fixed enables direct pairwise confirmation from explicit user choices alone. We therefore confirm behavioral candidates on 11,503 valid online side-by-side (SBS) user-choice pairs drawn from A/B experiment logs (question-disjoint from all benchmark test sets). In an online SBS experiment, the assistant displays two candidate answers side by side for the exact same query, and the user explicitly chooses the preferred answer without relying on implicit actions such as copying or screenshots. To retain valid selections and focus comparisons on response experience, SBS logs first undergo reading exposure-duration filtering to remove impulsive clicks, followed by content-quality filtering to discard pairs with large quality gaps.

Across SBS pairs differing on feature \(a\), we compute pairwise level win rates with Wilson 95\% confidence intervals and BH-corrected exact binomial tests (all four dimensions summarized in Appendix~\ref{app:behavioral-evidence}, Table~\ref{tab:sbs-validation-summary}). Direct user choices confirm key cross-scenario directions: upfront over mixed conclusions (75.45\%, 1,336 pairs), restrained over heavy emoji use (88.34\%, 403 pairs), moderate over extensive or absent examples (67.60\% and 61.31\%), composed moderate professionalism over low or overly rigid formality (71.36\% and 72.26\%), and clear assertive guidance over hedging (67.12\%, 438 pairs, all BH \(q<0.001\)). They also resolve context-dependent traits: medium granularity beats overly fragmented short blocks (61.11\%, 2,124 pairs, BH \(q<0.001\)), and proactivity depends on the contrast (passive beats proactive at 63.07\%, while proactive beats moderate at 56.25\%), motivating conditional follow-up restraint rather than a blanket ban. Experts then review ambiguous or safety-sensitive entries (preserving required risk caveats in medical, legal, policy, and restricted domains) to finalize the scenario-adaptive \emph{reference ideal state}.

\subsection{From the Reference Ideal State to Rubrics}
\label{sec:reference-ideal-rubrics}

We operationalize the reference ideal state into 14 executable, scenario-adaptive rubric criteria paired with precomputed deterministic text statistics and query metadata (\texttt{scenario}, \texttt{q\_type}, \texttt{complexity}, and domain flags, detailed in Appendix~\ref{app:rubric-criteria}, Table~\ref{tab:rubric-criteria}):
\begin{itemize}
    \item \textbf{Presentation (5 criteria):} structure degree, granularity, initial-screen information density, and emoji tone map to \emph{headings and sections}, \emph{list organization}, \emph{table use}, \emph{emoji use}, and \emph{sentence structure and density} (here initial-screen information density captures useful substance above the fold without empty filler, distinct from sentence density, which guards against visually dense walls of text).
    \item \textbf{Content organization (3 criteria):} \emph{conclusion placement} (significant in 10/23 mobile and 14/20 web scenarios, BH \(q<0.05\)) and initial-screen density map to \emph{opening strategy} and \emph{conclusion placement}, while redundancy (23/23 mobile scenarios, mean \(V=0.469\)), completeness, example use, and elaboration fold into \emph{logical progression}, adapting expected depth to scenario and complexity.
    \item \textbf{Interaction strategy (2 criteria):} proactivity, uncertainty expression, and disclaimers map to \emph{decision support} and \emph{unnecessary follow-up}.
    \item \textbf{Affective response (4 criteria):} professionalism, warmth, and conversational style map to \emph{persona and tone}, \emph{emotional reception}, \emph{language style}, and \emph{forms of address} (preferring equal informal second-person pronouns over distancing honorifics).
\end{itemize}
Scenario-specific notes supplied at judgment time govern exemptions such as omitting heavy headings on short or concept-explanation answers, waiving upfront conclusions on emotional or creative prompts, and tightening emoji restraint in serious domains.

Let \(\mathcal K\) denote the 14 criteria and \(\mathcal H\subset\mathcal K\) the four core whole-response criteria (\emph{persona and tone}, \emph{emotional reception}, \emph{logical progression}, and \emph{list organization}), which govern overall structural readability and communicative stance. Under the default two-tier aggregation protocol, these four core criteria carry preference weight \(w_k=3\) plus a 1-point compliance bonus to reward meeting baseline standards on primary experience pillars, while the remaining ten localized or conditional criteria carry \(w_k=1\). Because aggregation weights are configurable in our open-source evaluation kit, Appendix~\ref{app:weight-sensitivity} (Table~\ref{tab:rubric-weight-sensitivity}) also reports equal-criterion and equal-dimension re-aggregations without compliance bonuses.

In execution, the 14 criteria run in four grouped prompts across both presentation orders (4 groups \(\times\) 2 orders \(=\) 8 LLM judge calls per non-identical pair, while identical response texts are recorded directly as a tie). Reverse-order outputs are mapped back to \((r_A,r_B)\) and merged per criterion before aggregation: consistent preferences or a decisive preference paired with a tie determine \(z_k\in\{A,B\}\), opposite preferences or double ties merge to \(z_k=\mathrm{tie}\), and a pass flag \(p_{k,j}\) for candidate \(j\in\{A,B\}\) is set to \(\mathrm{true}\) only when both orders pass. Letting \(\mathbf{1}[\cdot]\) denote the indicator function, each candidate's aggregate score is computed once as
\begin{equation}
    S_j(x,r_A,r_B,s) = \sum_{k\in\mathcal K} w_k \mathbf{1}[z_k=j] + \sum_{k\in\mathcal H} \mathbf{1}[p_{k,j}=\mathrm{true}].
    \label{eq:rubric-score}
\end{equation}

Pass status and relative preference are judged independently so both responses can pass while one is preferred, and the higher aggregate score determines the overall pairwise winner (equal scores yield a tie). While this white-box Rubric protocol supports auditable cross-model diagnosis and structured preference-data annotation, its broad criterion boundaries and fixed discrete weights remain coarse for capturing fine-grained aesthetic trade-offs, motivating the human-annotated preference benchmarks in Section~\ref{sec:response-experience-benchmark} and the generative reward model in Section~\ref{sec:style-rm-alignment}.

%% file: sec/3_bench.tex
\section{RespExBench}
\label{sec:response-experience-benchmark}

RespExBench evaluates how LLM responses are presented, organized, and adapted to user needs in Chinese-language online interactions. It comprises a primary generated-response benchmark evaluated under the standardized Rubric protocol, two held-out preference-pair benchmarks for testing evaluators, and an open-source in-domain Style RM.

\subsection{Evaluation Scope}
\label{sec:benchmark-scope-tasks}

Four dimensions define the evaluation scope, operationalized by 14 scenario-adaptive criteria (five presentation, three content organization, two interaction strategy, and four affective response, with full definitions in Appendix~\ref{app:rubric-criteria}, Table~\ref{tab:rubric-criteria}):
\begin{enumerate}
    \item \textbf{Presentation:} Headings and sections, list organization, table use, emoji use, and sentence structure and density.
    \item \textbf{Content organization:} Opening strategy, upfront conclusion placement, and logical progression (including task-appropriate elaboration).
    \item \textbf{Interaction strategy:} Explicit decision support with governing conditions and restraint from unnecessary closing follow-ups.
    \item \textbf{Affective response:} Composed advisory tone, context-specific emotional reception, natural register, and equal second-person address.
\end{enumerate}

\subsection{Generated Response Evaluation}
\label{sec:benchmark-generation-task}
\label{sec:benchmark-evaluation-protocol}
\label{sec:benchmark-reference-evaluators}

\paragraph{Questions and reference responses.}
The generation task contains 476 anonymized diagnostic questions sampled from real-world online interactions across diverse task scenarios (led by product comparison, health/medical consultation, explanatory knowledge, education/career, and government/policy, with scenario and complexity counts in Appendix~\ref{app:data-and-release}). All models share identical conversation context and fixed retrieval passages, and every output is compared bidirectionally against a fixed pre-RL HY3-295B-A30B SFT reference response. RespExBench focuses on response experience under fixed retrieval context, complementing standard capability and factuality suites.

\paragraph{Evaluators and reported measures.}
\textbf{Rubric} is our primary cross-model evaluation protocol. Standardized cross-model benchmarking requires a model-agnostic, auditable judge that traces aggregate differences back to concrete behaviors across presentation, content organization, interaction strategy, and affective response. Running the 14 criteria in Equation~\ref{eq:rubric-score} on an external judge backbone meets these requirements without family affinity to the reference model. It reports overall pairwise win rates against the fixed SFT reference (ties counted as half a win) alongside four-dimension criterion compliance (pass rates averaged within and then across questions). In contrast, \textbf{Style RM} (trained strictly outside all test partitions) is a dedicated generative pairwise reward model (GRM) built for downstream GRPO alignment and serves as an in-domain reference on the preference benchmarks (Section~\ref{sec:style-rm-alignment}).

\subsection{Preference Judgment Evaluation}
\label{sec:benchmark-preference-task}

To benchmark reward models, rubric evaluators, and LLM judges directly, RespExBench provides two held-out preference sets that are strictly question-disjoint from each other and from all training and online SBS confirmation data (Section~\ref{sec:reference-ideal-refinement}):
\begin{enumerate}
    \item \textbf{Four-dimension multi-source benchmark (4,996 pairs).} Partitioned across presentation (1,297), content organization (1,665), interaction strategy (1,200), and affective response (834), this set combines 2,619 dimension-assigned human pairs, 396 unguided real-user SBS pairs, and 1,981 single-dimension targeted rewrites. Rubric differentials assigned human and SBS pairs to their primary dimension without altering original preference labels. Because Rubric defines this four-dimension partition, we evaluate Rubric directly on the separate unrouted 3,075-pair split instead.
    \item \textbf{Unrouted human-consensus set (3,075 pairs).} Drawn as a separate, question-disjoint split of five-expert human annotations without dimension routing, this set enables direct validation of Rubric alongside reward models and LLM judges against five-expert majority labels.
\end{enumerate}
Primary agreement counts ties as incorrect (strict agreement), supplemented on the 4,996-pair set by tie rate and half-tie agreement (ties counted as 0.5) to place discrete and continuous evaluators on an equal footing.

\subsection{Data Construction, Quality Control, and Release}
\label{sec:benchmark-data-construction}

Preference data draw on three sources: (i) five-expert human annotation by 93 annotators over six weeks (over 80,000 raw pairs filtered by consensus, tie removal, and question deduplication), (ii) real-user SBS choices filtered by reading exposure duration and content quality to discard pairs with large quality gaps, and (iii) single-dimension targeted rewriting preserving core facts. Across this pipeline, the reference ideal state and Rubric criteria play three bounded roles without generating automatic pseudo-labels for training:
\begin{itemize}
    \item \textbf{Annotation schema:} they define a shared four-dimension coordinate system for expert review, while independent five-expert voting decides holistic trade-offs and final verdicts.
    \item \textbf{Targeted rewriting:} they specify concrete editing targets for single-dimension rewrites under fixed core facts.
    \item \textbf{Filtering and routing:} they support criterion-conflict screening on training pairs and primary-dimension routing on the 4,996-pair test set without altering any human or user preference label.
\end{itemize}

Approximately 50,000 filtered pairs (including roughly 30,000 human-annotated pairs) train Style RM for downstream GRPO alignment (Section~\ref{sec:style-rm-alignment}), question-disjoint from all test partitions and online SBS confirmation pairs. We commit to open-sourcing the anonymized generation and preference benchmarks, the complete 14-criterion Rubric evaluation kit, and HuggingFace/vLLM-compatible Style RM weights. Full source-construction workflows, quality filters, PII scrubbing, ethics disclosures, and the complete release inventory are detailed in Appendix~\ref{app:data-and-release}.

%% file: sec/5_exp.tex
\section{Style RM and Experience Alignment}
\label{sec:style-rm-alignment}
\label{sec:style-rm-training}
\label{sec:style-rm-policy-alignment}

\paragraph{From Rubrics to a generative reward model.}
In our framework, Rubric serves as a model-agnostic diagnostic evaluator for cross-model benchmarking and as an auxiliary tool for preference-data production (Section~\ref{sec:benchmark-data-construction}). Online policy alignment via GRPO \citep{shao-etal-2024-deepseekmath}, however, requires a reward signal with different properties. Because rubric descriptions are deliberately broad and rely on fixed discrete weights, manually balancing context-dependent trade-offs across 14 criteria is difficult, and running eight LLM judge calls per pair produces coarse discrete scores with high tie rates on close candidates (23.61\% on the 1,635 general targeted rewrites, Appendix~\ref{app:source-breakdown}), which can reduce reward resolution and constrain rollout throughput. We therefore train a dedicated generative pairwise reward model (\textbf{Style RM}) on human, user-choice, and targeted-rewriting pairs to learn implicit multi-dimensional trade-offs directly from holistic preference verdicts and output continuous bidirectional preference scores at high throughput (Appendix~\ref{app:paired-uncertainty}, Table~\ref{tab:rubric-vs-style-rm}).

\paragraph{Generative pairwise reward modeling.}
We train Style RM on an MoE-A3B backbone for 24 hours on 32 GPUs using approximately 50,000 question-disjoint preference pairs spanning roughly 30,000 filtered five-expert human annotations alongside real-user SBS choices and single-dimension targeted rewrites. Each training example presents the conversation context \(x\) and an ordered response pair \((r_A, r_B)\) without retrieval passages or explicit rubric text, so the model learns implicit holistic experience trade-offs rather than matching rule strings.

Given a preferred response \(r_w\) and dispreferred response \(r_l\), let \(y_A\) and \(y_B\) denote the verdict tokens selecting the first or second candidate, respectively. We apply swapped-order augmentation and minimize cross-entropy loss masked strictly to the verdict token:
\begin{equation}
    \mathcal{L}_{\mathrm{RM}}(\theta) = -\mathbb{E}_{(x, r_w, r_l)}\!\left[\log P_\theta(y_A \mid x, r_w, r_l) + \log P_\theta(y_B \mid x, r_l, r_w)\right].
    \label{eq:style-rm-loss}
\end{equation}
At inference and during RL rollouts, Style RM evaluates each candidate \(r\) against a same-question reference \(r_{\mathrm{ref}}\) in both orders and averages the verdict probabilities into a presentation-order-averaged preference score for \(r\):
\begin{equation}
    u_\theta(x, r, r_{\mathrm{ref}}) = \frac{1}{2}\!\left(P_\theta(y_A \mid x, r, r_{\mathrm{ref}}) + P_\theta(y_B \mid x, r_{\mathrm{ref}}, r)\right).
    \label{eq:style-rm-utility}
\end{equation}
In each direction, \(P_\theta(y_A \mid \cdot)\) and \(P_\theta(y_B \mid \cdot)\) are normalized over \(\{y_A, y_B\}\) with no separate tie token, and pairwise verdicts threshold \(u_\theta\) at \(0.5\) (exact \(0.5\) yields a tie). This continuous bidirectional score lowers final ties to 2.63\% on the same 1,635 general targeted rewrites (1.26\% across all 4,996 pairs), requires only two lightweight forward passes per pair, and provides finer within-group reward resolution among strong candidates during GRPO rollouts.

\paragraph{Experience-aware GRPO alignment.}
Starting from the same pre-RL HY3-295B-A30B SFT checkpoint, we align the policy with GRPO over six days on 256 GPUs (256 prompts per batch, 16 sampled responses per prompt). During GRPO training, each same-question training reference \(r_{\mathrm{ref}}\) is pre-selected via best-of-\(N\) sampling from the pre-RL SFT checkpoint using Style RM (distinct from the fixed SFT reference used in offline benchmarking) so that pairwise comparisons retain informative contrast as the policy improves. During rollout scoring, each sampled response \(r_i\) receives the bidirectional experience utility \(u_\theta(x, r_i, r_{\mathrm{ref}})\) from Equation~\ref{eq:style-rm-utility} alongside standard task rewards for factual accuracy, instruction following, and task completion (full training hyperparameters in Appendix~\ref{app:paired-uncertainty}). Our alignment study compares GRPO trained with standard task rewards alone against GRPO incorporating Style RM's experience reward.

\section{Experimental Evaluation}
\label{sec:alignment-and-evaluation}

Our experiments investigate three questions: what response-experience differences RespExBench uncovers across generative models, how well existing evaluators and our reference evaluators align with response-experience preferences and human consensus, and whether Style RM improves downstream alignment of HY3-295B-A30B while maintaining core task quality.

\subsection{Experimental Setup}
\label{sec:alignment-evaluation-setup}

\paragraph{Generated response evaluation.}
\label{sec:alignment-comparison-protocol}
We evaluate 11 external generative models alongside two GRPO-trained HY3-295B-A30B configurations (without versus with Style RM) on the 476-question generation task with shared conversation context, fixed retrieval passages, and fixed pre-RL HY3-295B-A30B SFT reference responses (Section~\ref{sec:benchmark-generation-task}). Our primary evaluator, Rubric, runs on DeepSeek V4.1 Flash (temperature 0, thinking disabled) bidirectionally across all 14 criteria, reporting pairwise overall win rate against the fixed SFT reference (ties counted as 0.5) and four-dimension criterion compliance rates. Style RM provides supplementary bidirectional overall comparisons.

\paragraph{Preference judgment evaluation.}
\label{sec:evaluator-human-agreement}
We benchmark 11 evaluators on the 4,996-pair four-dimension multi-source set, spanning four pointwise reward models (two Skywork-Reward-V2 8B variants on Llama3.1 and Qwen3 \citep{liu-etal-2026-skywork-v2}, ArmoRM-8B \citep{wang-etal-2024-armorm}, and InternLM2-7B Reward \citep{cai-etal-2024-internlm2}), four pairwise or generative evaluators (RLHFlow Pair Preference-8B \citep{dong-etal-2024-rlhf-workflow}, RM-R1-14B \citep{chen-etal-2026-rmr1}, M-Prometheus-7B \citep{pombal-etal-2025-mprometheus}, and Prometheus2-7B \citep{kim-etal-2024-prometheus-2}), two prompted LLM judges (GPT-5.4 and DeepSeek V4.1 Flash given a shared four-dimension experience prompt on raw text, Appendix~\ref{app:prompts}), and Style RM as an in-domain reference. All pairwise evaluators run in both response orders (probability averaging for Style RM and RLHFlow, categorical voting for discrete judges, and valid-denominator handling without silent truncation detailed in Appendix~\ref{app:bidirectional-diagnostics}). We report strict agreement (ties counted as incorrect), tie rate, and half-tie agreement (ties counted as 0.5). Separately, we validate Style RM, Rubric, ArmoRM-8B, and raw-prompt DeepSeek V4.1 Flash on the unrouted 3,075-pair five-expert human-consensus set under strict agreement.

\subsection{Generated Response Evaluation}
\label{sec:generative-response-experience}
\label{sec:overall-experience-alignment}

\begin{figure*}[t]
    \centering
    \includegraphics[width=\textwidth]{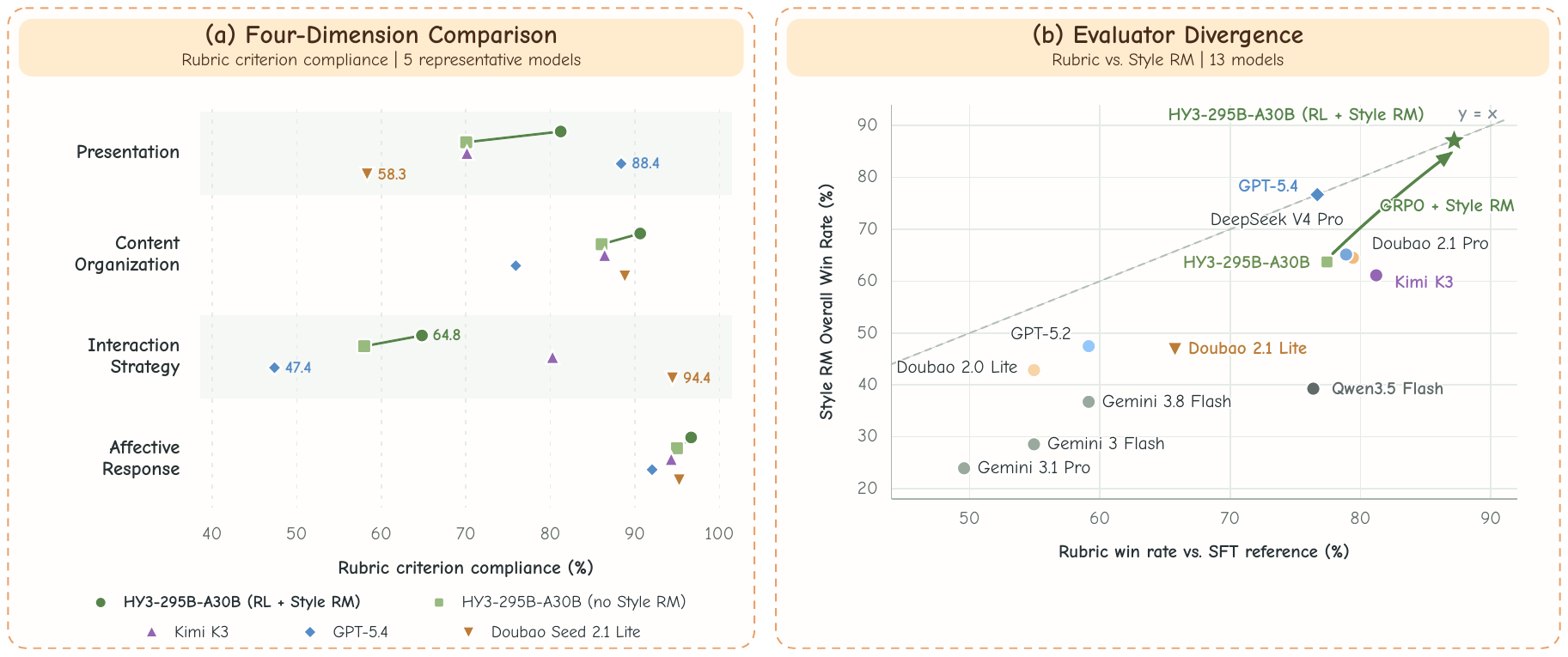}
    \caption{Visual diagnosis of generated response experience across 476 questions. (a) Four-dimension criterion compliance for representative models reveals opposite trade-offs across dimensions (GPT-5.4 excels on presentation but drops on interaction strategy, whereas Doubao Seed 2.1 Lite exhibits the reverse pattern) alongside broad gains for HY3-295B-A30B after Style RM alignment. Within each dimension, vertical marker offsets improve legibility, while horizontal positions encode compliance. Green links connect the with/without Style RM pair. (b) Rubric versus Style RM overall win rates across all 13 models show strong overall rank agreement (\(\rho=0.840\)) alongside remaining rank divergences among external models (such as Kimi K3 and Qwen3.5 Flash versus GPT-5.4) and the consistent within-family shift from HY3-295B-A30B to HY3-295B-A30B (RL with Style RM).}
    \label{fig:dimension-profiles-divergence}
\end{figure*}

Table~\ref{tab:generative-response-experience} reports primary Rubric results across all 13 models, and Figure~\ref{fig:dimension-profiles-divergence} visualizes representative four-dimension profiles alongside Rubric versus Style RM divergence.

\begin{table*}[t]
    \centering
    \small
    \setlength{\tabcolsep}{6.5pt}
    \renewcommand{\arraystretch}{1.15}
    \caption{Primary Rubric response-experience evaluation on 476 real-world questions, ordered by Rubric Overall, with four-dimension compliance profiles serving as the primary diagnostic breakdown. Overall reports pairwise win rate (\%) against the fixed SFT HY3-295B-A30B reference responses across all 476 questions (ties counted as half a win) with 95\% bootstrap confidence intervals (10,000 question resamples). Dimension columns report Rubric criterion compliance (\%) across all 476 questions. Pres., Org., Interact., and Affect. denote presentation, content organization, interaction strategy, and affective response. Supplementary Style RM win rates are reported separately in Appendix~\ref{app:style-rm-generation} (Table~\ref{tab:style-rm-generation-supplement}).}
    \label{tab:generative-response-experience}
    \begin{tabular}{lrcrrrr}
        \toprule
        & \multicolumn{6}{c}{\textbf{Rubric-based evaluation}} \\
        \cmidrule(lr){2-7}
        \textbf{Model} & \textbf{Overall} & \textbf{95\% CI} & \multicolumn{4}{c}{\textbf{Criterion compliance (\%)}} \\
        \cmidrule(lr){4-7}
        & \textbf{(Win \%)} & \textbf{(Win \%)} & \textbf{Pres.} & \textbf{Org.} & \textbf{Interact.} & \textbf{Affect.} \\
        \midrule
        \textbf{HY3-295B-A30B (RL with Style RM)} & \textbf{87.18} & [84.14, 90.02] & 81.22 & 90.62 & 64.81 & 96.64 \\
        Kimi K3 & 81.20 & [77.73, 84.56] & 70.13 & 86.41 & 80.25 & 94.28 \\
        Doubao Seed 2.1 Pro & 79.41 & [75.74, 82.88] & 70.76 & 89.85 & 86.34 & 94.85 \\
        DeepSeek V4 Pro & 78.89 & [75.21, 82.46] & 75.55 & 87.75 & 74.89 & 93.17 \\
        \textbf{HY3-295B-A30B} & 77.42 & [73.63, 81.09] & 70.04 & 86.06 & 57.98 & 94.96 \\
        GPT-5.4 & 76.68 & [73.00, 80.36] & 88.36 & 75.91 & 47.37 & 92.02 \\
        Qwen3.5 Flash & 76.37 & [72.69, 80.04] & 80.13 & 82.63 & 71.53 & 85.45 \\
        Doubao Seed 2.1 Lite & 65.76 & [61.55, 69.85] & 58.32 & 88.80 & 94.43 & 95.22 \\
        GPT-5.2 & 59.14 & [54.94, 63.45] & 74.54 & 71.71 & 25.11 & 93.96 \\
        Gemini 3.8 Flash & 59.14 & [54.83, 63.34] & 59.62 & 81.93 & 87.61 & 89.81 \\
        Gemini 3 Flash Preview & 54.94 & [50.63, 59.24] & 65.13 & 79.27 & 81.83 & 87.82 \\
        Doubao Seed 2.0 Lite & 54.94 & [50.53, 59.35] & 58.87 & 85.78 & 92.65 & 91.96 \\
        Gemini 3.1 Pro Preview & 49.58 & [45.17, 53.99] & 58.82 & 76.68 & 75.74 & 81.14 \\
        \bottomrule
    \end{tabular}
\end{table*}

\paragraph{Dimensional asymmetries and criterion-level causes.}
\label{sec:experience-dimensions-scenarios}
Dimension-level profiles reveal trade-offs that an overall win rate can mask (Figure~\ref{fig:dimension-profiles-divergence}a). GPT-5.4 leads all external models on presentation (88.36\%) yet drops to 47.37\% on interaction strategy, whereas Doubao Seed 2.1 Lite shows the reverse pattern (94.43\% interaction strategy versus 58.32\% presentation). Single-response affective compliance is uniformly high (81.14--96.64\%) because most queries are objective and require only a composed baseline tone, whereas interaction strategy spans 25.11--94.43\%. Because models exhibit opposing dimensional strengths and alternative weightings reorder asymmetric models (Appendix~\ref{app:weight-sensitivity}, Table~\ref{tab:rubric-weight-sensitivity}), any single scalar ranking depends on weighting (adjacent upper-tier models such as Kimi K3 at 81.20\%, Doubao Seed 2.1 Pro at 79.41\%, and DeepSeek V4 Pro at 78.89\% also have overlapping 95\% marginal bootstrap intervals). Four-dimension and criterion-level profiles therefore constitute RespExBench's primary diagnostic output rather than the default \(W_0\) scalar rank alone.

Criterion-level checks isolate the underlying behaviors: GPT-5.4 excels on conclusion placement (93.28\%) and list organization (92.65\%) but struggles on logical progression (43.28\%) and avoiding unnecessary follow-up (30.88\%), while Doubao Seed 2.1 Lite scores low on list organization (17.02\%) and sentence density (18.49\%). The lower interaction-strategy scores of GPT-5.4 and GPT-5.2 reflect divergent product interaction norms, where frequent closing follow-up prompts and clarification requests conflict with the criterion's preference for concise, self-contained completion on sufficiently specified queries.

\paragraph{Rubric versus Style RM divergence.}
Rubric and Style RM correlate strongly across the 13 models (Spearman \(\rho=0.840\)) and align closely on HY3-295B-A30B (RL with Style RM) (87.18\% versus 87.08\%) and GPT-5.4 (76.68\% each). However, 10 of 11 external models fall below the \(y=x\) diagonal under Style RM, with large drops for Kimi K3 (81.20\% to 61.13\%) and Qwen3.5 Flash (76.37\% to 39.29\%) (Figure~\ref{fig:dimension-profiles-divergence}b and Appendix~\ref{app:style-rm-generation}). Pair-level diagnostics (Appendix~\ref{app:style-rm-generation}) show that this gap aligns primarily with dense visual formatting such as frequent tables, heavy emoji, and repeated horizontal rules, where Style RM agreement on Rubric-winning answers is 68.1\% without these elements versus 44.9\% when two or more co-occur, whereas GPT-5.4's sparse formatting yields balanced two-way disagreements. This gap reflects the difference between transparent criterion-level scoring and an in-domain proxy reward model trained on holistic preferences, supporting our use of the external Rubric protocol for standardized cross-model benchmarking.

\paragraph{Human validation on generated outputs.}
To validate Rubric directly on natural frontier-model generations beyond our preference-pair benchmarks, we collected five-annotator independent pairwise judgments with majority voting on a held-out 114-question generation subset spanning five upper-tier models (Kimi K3, Doubao Seed 2.1 Pro, DeepSeek V4 Pro, HY3-295B-A30B, and GPT-5.4). On this subset, Rubric reaches 68.42\% agreement with human majority preferences (78/114, 95\% Wilson CI [59.41\%, 76.23\%]), consistent with its 65.4\% agreement on the 3,075-pair preference set and the \(\approx\)67\% leave-one-out human reference, and is consistent with the human model-level ordering across these five models.

\paragraph{Equal-weight re-aggregation.}
Re-aggregating identical per-criterion judgments under equal criterion weights (\(\rho=0.928\)) and equal dimension weights (\(\rho=0.840\)) without compliance bonuses (Appendix~\ref{app:weight-sensitivity}, Table~\ref{tab:rubric-weight-sensitivity}) illustrates why scalar totals cannot replace multi-dimensional profiles. Under every weighting, HY3-295B-A30B (RL with Style RM) ranks first and retains a +9.77 to +14.29 point paired gain over the task-reward-only HY3-295B-A30B GRPO baseline. By contrast, switching from \(W_0\) to equal dimension weights (\(W_2\)) reorders asymmetric models along their stronger dimensions: GPT-5.4 shifts from 76.68\% to 57.35\% as interaction strategy receives equal weight, while Doubao Seed 2.1 Lite rises from 65.76\% to 75.11\%. RespExBench therefore centers model diagnosis on four-dimension and criterion-level profiles and treats overall win rate as a configurable summary.

\paragraph{Cross-family judge stability.}
Re-scoring all 13 models with two cross-family judges, Qwen3.5-397B-A17B and Qwen3.5 Flash (Appendix~\ref{app:judge-backbone-stability}, Tables~\ref{tab:cross-judge-stability} and~\ref{tab:cross-judge-dimensions}), preserves high overall rank correlation (\(\rho=0.966\) and \(0.863\)), over 89\% criterion-level decisive agreement, the same opposite dimension profiles across asymmetric models, and strictly positive paired GRPO gains from Style RM (+11.00 and +6.63 points).

\subsection{Preference Evaluator Performance}
\label{sec:preference-evaluator-performance}
\label{sec:evaluator-agreement-sources}

\begin{figure*}[t]
    \centering
    \includegraphics[width=\textwidth]{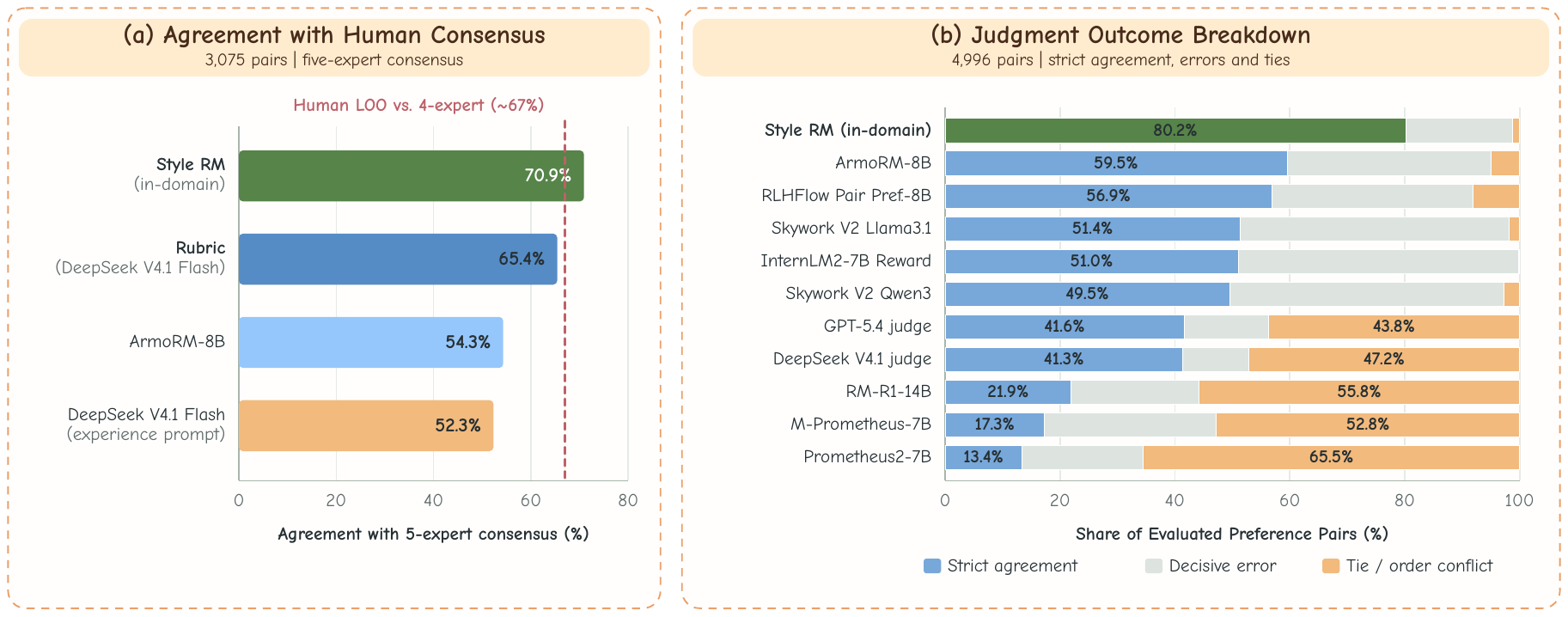}
    \caption{Preference evaluator reliability across human consensus and multi-source benchmarks. (a) Agreement on the separate 3,075-pair five-expert human-consensus set (ties counted as incorrect), shown alongside leave-one-out human agreement against the remaining four-expert majority (\(\approx\)67\%). (b) Decomposition of judgments on the 4,996-pair four-dimension multi-source set into strict agreement, decisive errors, and bidirectional ties/order conflicts. Discrete zero-shot judges incur heavy strict-agreement penalties relative to probability-averaging models.}
    \label{fig:evaluator-reliability}
\end{figure*}

Table~\ref{tab:preference-evaluator-agreement} evaluates 10 general-purpose preference evaluators on the 4,996-pair four-dimension benchmark alongside Style RM as an in-domain proxy reward model. Because Rubric differentials define the primary-dimension partition for human and SBS pairs in the 4,996-pair split, Rubric is omitted from Table~\ref{tab:preference-evaluator-agreement}. Instead, Figure~\ref{fig:evaluator-reliability} evaluates Rubric directly on the strictly question-disjoint, unrouted 3,075-pair five-expert human-consensus set and decomposes bidirectional tie and error rates.

\begin{table*}[t]
    \centering
    \small
    \setlength{\tabcolsep}{5.5pt}
    \renewcommand{\arraystretch}{1.15}
    \caption{Preference-label agreement (\%) on the 4,996-pair four-dimension multi-source evaluation set (1,297 presentation, 1,665 content organization, 1,200 interaction strategy, and 834 affective response pairs), computed over each evaluator's valid predictions (exact valid counts and common-subset sensitivity in Appendix~\ref{app:bidirectional-diagnostics}, Table~\ref{tab:evaluator-bidirectional-diagnostics}). Strict columns count ties as incorrect, whereas Half-tie counts ties as 0.5.}
    \label{tab:preference-evaluator-agreement}
    \begin{tabular}{lrrrrrrr}
        \toprule
        & \multicolumn{5}{c}{\textbf{Strict agreement (Tie = 0, \%)}} & & \\
        \cmidrule(lr){2-6}
        \textbf{Evaluator} & \textbf{Overall} & \textbf{Pres.} & \textbf{Org.} & \textbf{Interact.} & \textbf{Affect.} & \textbf{Tie (\%)} & \textbf{Tie = 0.5} \\
        \midrule
        \multicolumn{8}{l}{\textit{Off-the-shelf reward models}} \\
        ArmoRM-8B & 59.52 & 70.63 & 58.75 & 57.80 & 44.66 & 5.04 & 62.04 \\
        RLHFlow Pair Preference-8B & 56.88 & 70.53 & 51.36 & 59.82 & 40.23 & 8.07 & 60.92 \\
        Skywork V2 Llama3.1-8B & 51.37 & 56.86 & 51.08 & 44.06 & 53.69 & 1.90 & 52.32 \\
        InternLM2-7B Reward & 51.00 & 63.42 & 47.89 & 41.90 & 50.90 & 0.26 & 51.13 \\
        Skywork V2 Qwen3-8B & 49.49 & 59.47 & 48.09 & 38.90 & 51.68 & 2.69 & 50.83 \\
        RM-R1-14B & 21.94 & 27.17 & 21.08 & 14.87 & 25.58 & 55.84 & 49.86 \\
        M-Prometheus-7B & 17.32 & 14.18 & 21.23 & 13.11 & 20.53 & 52.79 & 43.71 \\
        Prometheus2-7B & 13.38 & 12.06 & 14.97 & 11.27 & 15.29 & 65.54 & 46.15 \\
        \midrule
        \multicolumn{8}{l}{\textit{Prompted LLM judges (response-experience criteria, raw text)}} \\
        GPT-5.4 judge & 41.57 & 50.44 & 39.64 & 39.62 & 34.55 & 43.77 & 63.46 \\
        DeepSeek V4.1 Flash judge & 41.34 & 54.59 & 43.33 & 35.00 & 25.90 & 47.21 & 64.94 \\
        \midrule
        \multicolumn{8}{l}{\textit{In-domain proxy reward model}} \\
        \textbf{Style RM} & \textbf{80.16} & 79.03 & 79.82 & 86.92 & 72.90 & 1.26 & \textbf{80.79} \\
        \bottomrule
    \end{tabular}
\end{table*}

\paragraph{Transfer gaps across dimensions and sources.}
Off-the-shelf helpfulness reward models transfer only partially to Chinese response experience: ArmoRM-8B (59.52\%) and RLHFlow (56.88\%) reach \(\approx\)70.5\% on presentation, where formatting overlaps with general quality, but drop on organization (51.36--58.75\%), interaction strategy (57.80--59.82\%), and affective response (40.23--44.66\%).

The cleanest external-validity slice is the 396 unguided real-user SBS pairs in Appendix~\ref{app:source-breakdown} (Table~\ref{tab:evaluator-source-breakdown}), which carry no annotation-guideline prompts. On this slice, Style RM reaches 77.27\% strict agreement (95\% Wilson CI [72.89\%, 81.13\%], 77.78\% half-tie), compared with 45.00--53.26\% for off-the-shelf continuous reward models and 31.07--32.83\% strict (57.83--59.01\% half-tie) for prompted LLM judges. Evaluated directly on the unguided real-user SBS pairs without dimension routing, Rubric reaches 64.4\% strict agreement (5.6\% tie rate, 67.2\% half-tie). Across the full 4,996-pair multi-source set (including matched-source human pairs and single-dimension rewrites), Style RM serves as an in-domain proxy reward model trained for Chinese response-experience alignment, reaching 80.16\% strict agreement (80.79\% half-tie, and 82.86\% on the 2,619 dimension-assigned human pairs), with affective response remaining its hardest dimension (72.90\%).

\paragraph{Agreement with human consensus and evaluator roles.}
The strictly question-disjoint, unrouted 3,075-pair five-expert human-consensus set (annotated under our four-dimension schema, Figure~\ref{fig:evaluator-reliability}a) provides the clearest controlled methodological test. On the identical DeepSeek V4.1 Flash backbone, switching from raw experience prompting (52.3\%) to the structured Rubric protocol raises strict agreement to 65.4\% (+13.1 points), outperforming ArmoRM-8B (54.3\%) and approaching the \(\approx\)67\% leave-one-out human-consensus reference (additional diagnostics in Appendix~\ref{app:source-breakdown}). As an in-domain proxy trained on matched five-expert and SBS preference data, Style RM reaches 70.9\% strict agreement on the same set. The two evaluators serve complementary roles (Section~\ref{sec:style-rm-alignment}): Rubric provides auditable, training-free criterion diagnosis for cross-model benchmarking, while Style RM acts as a high-throughput in-domain proxy reward model that captures holistic group-consensus trade-offs for RL.

\paragraph{Order sensitivity and discrete tie penalties.}
\label{sec:evaluator-errors}
Low strict agreement among discrete generative judges is driven largely by bidirectional order conflicts (Figure~\ref{fig:evaluator-reliability}b and Appendix~\ref{app:bidirectional-diagnostics}, Table~\ref{tab:evaluator-bidirectional-diagnostics}). Reversing response order yields final ties on 52.79--65.54\% of pairs for Prometheus2, M-Prometheus, and RM-R1, and on 43.77--47.21\% for GPT-5.4 and DeepSeek V4.1 Flash (including 36.63\% and 38.46\% direct order conflicts). Probability-averaging models such as RLHFlow resolve most directional disagreements into non-ties, and scoring ties as 0.5 puts both paradigms on equal footing: DeepSeek V4.1 Flash (64.94\%) and GPT-5.4 (63.46\%) overtake ArmoRM-8B (62.04\%) and RLHFlow (60.92\%), while Style RM still leads by over 15 points (80.79\%).

On the identical DeepSeek V4.1 Flash backbone, replacing whole-response prompting with the full Rubric protocol (14 criteria plus deterministic text statistics) cuts pair-level final ties nearly in half on the 1,635 general targeted rewrites (from 44.25\% to 23.61\%) and lifts strict agreement from 42.72\% to 54.98\% (and by +13.1 points on the 3,075 human-consensus set). It also keeps criterion-level bidirectional order conflict low at 9.06\% on the 4,996 preference pairs and 12.48\% on the 476 generation tasks (Appendix~\ref{app:source-breakdown}).

\subsection{Alignment with Style RM}
\label{sec:alignment-application}

\begin{figure*}[t]
    \centering
    \includegraphics[width=\textwidth]{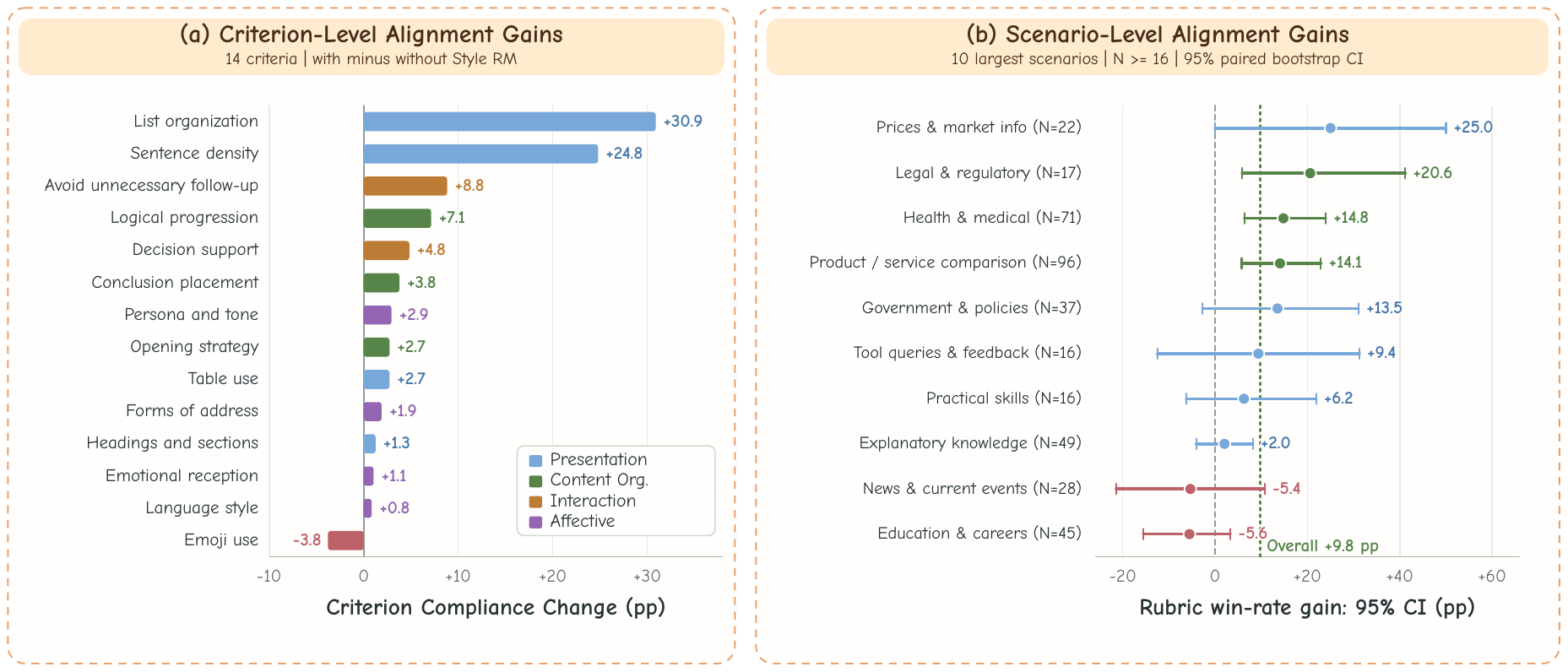}
    \caption{Fine-grained alignment diagnostics comparing HY3-295B-A30B trained with versus without Style RM. (a) Criterion-level compliance changes across all 14 Rubric criteria, color-coded by dimension, show 13 improvements led by list organization (+30.9 pp), sentence density (+24.8 pp), and avoiding unnecessary follow-up (+8.8 pp), alongside one slight decline in emoji use (\(-3.8\) pp). (b) Paired Rubric win-rate gains with 95\% bootstrap confidence intervals across the 10 largest scenarios (\(N \ge 16\), covering 83.4\% of the benchmark, 397/476 questions) highlight the largest gains in high-volume practical and decision-oriented scenarios (legal, health/medical, product comparison, and prices/market information), while smaller or factual-lookup scenarios show narrower differences.}
    \label{fig:alignment-gains-scenarios}
\end{figure*}

\paragraph{Overall, criterion-level, and structural gains.}
Across the two GRPO-trained HY3-295B-A30B configurations from Section~\ref{sec:style-rm-alignment}, incorporating Style RM lifts the paired Rubric win rate against fixed SFT references from 77.42\% to 87.18\% (+9.77 percentage points, 95\% paired bootstrap CI [5.88, 13.66], with supplementary Style RM scores in Appendix~\ref{app:style-rm-generation}). Positive gains hold across all four dimensions (+11.18 presentation, +6.83 interaction strategy, +4.55 content organization, +1.68 affective response), every alternative Rubric weighting (+10.92 to +14.29 points, Appendix~\ref{app:weight-sensitivity}), and both cross-family Qwen judges (+11.00 and +6.63 points, Appendix~\ref{app:judge-backbone-stability}).

Plain-text length shows no statistically significant change (\(-9.08\) characters, 95\% CI [\(-34.96\), 17.24]), while raw Markdown grows by +40.41 characters from added headings and list markup aligned with the main presentation gains. Exact opening-phrase repetition remains 0.00\%, and 13 of 14 criteria improve, led by list organization (+30.88 pp), sentence density (+24.79 pp), avoiding unnecessary follow-up (+8.82 pp), and logical progression (+7.14 pp), with only emoji use declining slightly (\(-3.78\) pp) (Figure~\ref{fig:alignment-gains-scenarios}a, Appendix~\ref{app:paired-uncertainty}). Follow-up restraint (42.44\%) and list organization (62.39\%) remain the main areas for further improvement (qualitative excerpts and full rendered side-by-side comparisons in Appendix~\ref{app:case-analysis}, Table~\ref{tab:alignment-response-excerpts} and Figure~\ref{fig:rendered-cases}).

\paragraph{Scenario heterogeneity, blind human evaluation, and online A/B testing.}
Gains concentrate in high-volume practical and decision-oriented scenarios (Figure~\ref{fig:alignment-gains-scenarios}b, full CIs in Appendix~\ref{app:paired-uncertainty}): legal/regulatory (+20.59 pp), health/medical (+14.79 pp), and product/service comparison (+14.06 pp) achieve strictly positive 95\% CIs, prices/market information (+25.00 pp) reaches the zero boundary, and smaller or knowledge-oriented slices show modest, higher-variance differences within their sample sizes. Outside our offline protocol, blind pairwise human evaluation on over 500 real-world queries without Rubric guidelines favored the Style RM-aligned model, and live online A/B testing showed positive gains in long-term user retention (exact proprietary business metrics are omitted).

\paragraph{Basic task quality.}
\label{sec:alignment-basic-task-performance}

To check whether experience alignment affects core capability, we evaluate both HY3-295B-A30B configurations on an independent seven-dimension task-quality suite covering over 7,000 real-world queries scored by DeepSeek V4.1 on a 10-point scale (Table~\ref{tab:alignment-basic-task-performance}).

\begin{table}[t]
    \centering
    \small
    \setlength{\tabcolsep}{5pt}
    \renewcommand{\arraystretch}{1.15}
    \caption{Basic task quality without and with Style RM on an independent seven-dimension task-quality suite (over 7,000 queries, scored by DeepSeek V4.1 on a 10-point scale). Mean is the equal-weight average of the seven dimensions. Higher is better. \(\Delta\) is the with-minus-without difference computed before rounding.}
    \label{tab:alignment-basic-task-performance}
    \begin{tabular}{lrrr}
        \toprule
        \textbf{Metric} & \textbf{Without} & \textbf{With} & \textbf{\(\Delta\)} \\
        \midrule
        \textbf{Mean} & \textbf{9.06} & \textbf{9.15} & \textbf{+0.09} \\
        \midrule
        Primary request fulfillment & 9.48 & 9.58 & +0.10 \\
        Instruction following & 9.12 & 9.45 & +0.33 \\
        Multi-turn continuity & 8.63 & 8.48 & \(-0.15\) \\
        Information coverage & 8.58 & 8.64 & +0.06 \\
        Redundancy control & 8.77 & 8.93 & +0.16 \\
        Core factual accuracy & 9.59 & 9.64 & +0.05 \\
        Supplementary factual accuracy & 9.25 & 9.35 & +0.10 \\
        \bottomrule
    \end{tabular}
\end{table}

Mean task quality does not decline (moving from 9.06 to 9.15), with higher scores on six of seven dimensions including instruction following (+0.33), redundancy control (+0.16), primary request fulfillment (+0.10), and both factual accuracy metrics (+0.05 and +0.10), although multi-turn continuity decreases by 0.15, an expected trade-off between tighter single-turn closure (curbing unnecessary follow-up prompts) and proactive multi-turn continuation.

\section{Conclusion}
\label{sec:conclusion}

We introduced RespExBench, a benchmark for response experience grounded primarily in Chinese-language online interactions. Behavioral analysis, online SBS pairwise confirmation, and expert revision connect scenario-specific reference levels to 14 executable criteria. Generated response evaluation reveals uneven performance across presentation, content organization, interaction strategy, and affective response, with weaknesses in logical progression, follow-up behavior, and list construction that aggregate scores obscure. Preference-pair evaluation separately examines correspondence with constructed labels and human consensus. As a downstream application, Style RM raises HY3-295B-A30B's paired Rubric win rate through GRPO (+9.77 percentage points, concentrated in practical and decision-oriented scenarios) with no significant change in plain-text length and without lowering mean basic task quality, corroborated by blind human evaluation and live online A/B retention. Together, these results demonstrate how fine-grained experience evaluation can support model diagnosis and targeted alignment.

%% file: sec/6_limit.tex
\section{Limitations}
\label{sec:limitations}

RespExBench is grounded primarily in Chinese-language online interactions, so its behavioral evidence, reference ideal state, and model rankings reflect the user populations and product conventions of this setting. Cross-language, cross-cultural, and cross-domain transfer remain untested. While our four-dimension structure is general, preferences over interaction norms, conversational register, conclusion placement, and emotional tone vary across communities and require local validation.

Because the 476-question generation benchmark standardizes retrieval context without independently gating factual correctness across all evaluated models, RespExBench is intended to complement rather than replace capability and factuality benchmarks.

Finally, while blind human evaluation and live online A/B testing directionally corroborate our offline alignment gains, confidentiality constraints prevent releasing exact online or blind-evaluation magnitudes. Third-party reproducible comparisons therefore rely on the offline benchmark. Although cross-family re-scoring confirms strong rank stability across judge backbones (Appendix~\ref{app:judge-backbone-stability}), absolute win rates still vary with judge calibration and Style RM remains grounded in the HY3 model family. Broader multi-family judge ensembles remain a useful direction for future work.

%% file: sec/7_sup.tex
\section{Behavioral Evidence and Rubric Criteria}
\label{app:behavioral-and-rubric}

\subsection{Signal Grading, Representative Feature Summary, and SBS Confirmation}
\label{app:behavioral-evidence}

In the 200,023-session diagnostic sample (857,221 responses) drawn from large-scale online interaction logs, each candidate behavioral field receives a composite signal reliability score combining five normalized factors:
\begin{equation}
\begin{aligned}
    u_{\mathrm{sig}}(b) ={} & 0.25\,s_{\mathrm{lift}}(b) + 0.20\,s_{\mathrm{mut}}(b) + 0.20\,s_{\mathrm{uid}}(b) \\
    & + 0.20\,s_{\mathrm{exp}}(b) + 0.15\,s_{\mathrm{vol}}(b),
\end{aligned}
    \label{eq:signal-usability}
\end{equation}
where \(s_{\mathrm{lift}}(b)\) applies a saturating transform \(1-\exp(-L)\) to the primary anchor lift and then multiplies the transformed score by sample-size shrinkage \(\min(n_b/500, 1)\) and a polarity-consistency factor (0.65 when both positive and negative anchor lifts are elevated), \(s_{\mathrm{mut}}(b)\) is the normalized eigenvector centrality of absolute cosine similarity across positive/negative lift profiles, \(s_{\mathrm{uid}}(b)=\min(n_{\mathrm{uid}}(b)/1000, 1)\) measures distinct-user diversity, \(s_{\mathrm{exp}}(b)\) is the share of events with reading exposure of at least 5 seconds (filtering accidental clicks for copying and text selection), and \(s_{\mathrm{vol}}(b)=\min(n_b/1000, 1)\) captures event volume. Fields are grouped into Grade A (\(u_{\mathrm{sig}}\ge 0.70\)), Grade B (\([0.50, 0.70)\)), Grade C (\([0.30, 0.50)\)), and Grade D (\(<0.30\)).

For within-scenario behavioral testing, scenarios require at least 10 positive and 10 negative responses (yielding 23 tested mobile scenarios across 345 pairs and 20 tested web scenarios across 300 pairs), and candidate reference levels require minimum sample support \(n \ge 15\). Table~\ref{tab:full-feature-summary} summarizes representative cross-scenario association evidence across core features spanning presentation, content organization, and affective response (overall totals remain 106/345 mobile and 129/300 web pairs at BH \(q<0.05\), while remaining interaction and structural traits are further clarified through same-question SBS pairwise confirmation). Under user-clustered bootstrap resampling (500 whole-user resamples) on core product-comparison cells, candidate selections remain highly stable across both platforms (98.2\%--100.0\% re-selection for upfront conclusions and low redundancy). As a length sensitivity check, stratifying responses into within-scenario plain-text length quintiles under Cochran--Mantel--Haenszel conditional tests with per-platform BH correction retains 101/106 (95.28\%) significant mobile associations and 115/129 (89.15\%) significant web associations, with core signals remaining highly stable (redundancy 23/23 mobile and 19/20 web, initial-screen information density 18/18 and 17/17, and conclusion placement 10/10 and 13/14). Table~\ref{tab:reference-level-examples} provides concrete level-by-level contingency examples for product comparison queries, and Table~\ref{tab:sbs-validation-summary} reports representative same-question pairwise contrasts across all four dimensions on the 11,503 valid online SBS pairs with Wilson 95\% confidence intervals and BH-corrected two-sided exact binomial tests.

\begin{table*}[htbp]
    \centering
    \footnotesize
    \setlength{\tabcolsep}{3.5pt}
    \renewcommand{\arraystretch}{1.14}
    \caption{Representative within-scenario behavioral association summary across core features on the mobile (23 tested scenarios) and web (20 tested scenarios) samples. Sig.\ columns report the number of scenarios reaching BH \(q<0.05\), and Mean \(V\) reports the average Cram\'er's \(V\) across tested scenarios. Across all 15 descriptive features, 106/345 mobile and 129/300 web scenario-feature pairs reach BH \(q<0.05\).}
    \label{tab:full-feature-summary}
    \sbox0{\begin{tabular}{@{}llrrrrl@{}}
        \toprule
        & & \multicolumn{2}{c}{\textbf{Mobile (23)}} & \multicolumn{2}{c}{\textbf{Web (20)}} & \\
        \cmidrule(lr){3-4}\cmidrule(lr){5-6}
        \textbf{Dimension} & \textbf{Descriptive feature} & \textbf{Sig.} & \textbf{Mean \(V\)} & \textbf{Sig.} & \textbf{Mean \(V\)} & \textbf{Predominant significant level(s)} \\
        \midrule
        Presentation & Initial-screen info.\ density & 18/23 & 0.221 & 17/20 & 0.299 & High \\
        & Paragraph / list granularity & 2/23 & 0.122 & 6/20 & 0.166 & Scenario-dependent \\
        & Emoji tone & 1/23 & 0.080 & 6/20 & 0.141 & None / light \\
        \midrule
        Content org. & Redundancy & 23/23 & 0.469 & 20/20 & 0.560 & Low \\
        & Answer completeness & 21/23 & 0.303 & 19/20 & 0.446 & Complete \\
        & Conclusion placement & 10/23 & 0.147 & 14/20 & 0.210 & Upfront \\
        & Example use & 8/23 & 0.142 & 8/20 & 0.158 & Moderate (extensive in legal/media) \\
        & Detail / elaboration level & 2/23 & 0.104 & 5/20 & 0.138 & Moderate / scenario-dependent \\
        \midrule
        Affective & Professionalism & 6/23 & 0.125 & 8/20 & 0.183 & Moderate (high in formal tasks) \\
        & Conversational style & 6/23 & 0.102 & 2/20 & 0.086 & Moderate \\
        & Warmth & 4/23 & 0.113 & 2/20 & 0.082 & Moderate \\
        \bottomrule
    \end{tabular}}\ifdim\wd0>\linewidth\resizebox{\linewidth}{!}{\usebox0}\else\usebox0\fi
\end{table*}

\begin{table*}[htbp]
    \centering
    \footnotesize
    \setlength{\tabcolsep}{4.5pt}
    \renewcommand{\arraystretch}{1.15}
    \caption{Representative level-by-level contingency tables from the mobile behavioral analysis sample for product comparison queries. Positive-feedback rates are computed within the filtered sample, \(n\) is the response count per level, and Cram\'er's \(V\) and BH-adjusted \(q\) describe the scenario-feature association. Bold levels denote selected candidates.}
    \label{tab:reference-level-examples}
    \sbox0{\begin{tabular}{@{}llrrrr@{}}
        \toprule
        \textbf{Scenario / feature} & \textbf{Feature level} & \textbf{Positive (\%)} & \textbf{\(n\)} & \textbf{\(V\)} & \textbf{BH \(q\)} \\
        \midrule
        Product comparison: Example use & No examples & 60.24 & 415 & 0.146 & \(1.70\times10^{-5}\) \\
        & \textbf{Moderate examples} & \textbf{75.00} & 404 & & \\
        & Extensive examples & 60.20 & 407 & & \\
        \midrule
        Product comparison: Conclusion placement & Buried & 5.88 & 17 & 0.161 & \(1.10\times10^{-6}\) \\
        & Mixed & 57.34 & 143 & & \\
        & \textbf{Upfront} & \textbf{67.07} & 1,066 & & \\
        \midrule
        Product comparison: Redundancy & \textbf{Low} & \textbf{76.39} & 1,004 & 0.508 & \(7.22\times10^{-67}\) \\
        & Moderate & 17.22 & 180 & & \\
        & High & 0.00 & 42 & & \\
        \bottomrule
    \end{tabular}}\ifdim\wd0>\linewidth\resizebox{\linewidth}{!}{\usebox0}\else\usebox0\fi
\end{table*}

\begin{table*}[htbp]
    \centering
    \footnotesize
    \setlength{\tabcolsep}{3.5pt}
    \renewcommand{\arraystretch}{1.14}
    \caption{Representative same-question pairwise contrasts spanning all four dimensions across the 11,503 valid online SBS user-choice pairs. Each row evaluates pairs in which the two candidate responses differ on the target feature, reporting user-selected win/loss counts, win rate (\%), Wilson 95\% confidence interval, and two-sided exact binomial BH-adjusted \(q\)-value.}
    \label{tab:sbs-validation-summary}
    \sbox0{\begin{tabular}{@{}lllrrcc@{}}
        \toprule
        \textbf{Dimension} & \textbf{Feature} & \textbf{Pairwise contrast} & \textbf{Wins / Losses} & \textbf{Win (\%)} & \textbf{Wilson 95\% CI} & \textbf{BH \(q\)} \\
        \midrule
        Presentation & Emoji tone & None vs.\ heavy & 356 / 47 & 88.34 & [84.84, 91.12] & \(<0.001\) \\
        & Paragraph / list granularity & Medium vs.\ short & 1,298 / 826 & 61.11 & [59.02, 63.16] & \(<0.001\) \\
        \midrule
        Content org. & Conclusion placement & Upfront vs.\ mixed & 1,008 / 328 & 75.45 & [73.07, 77.68] & \(<0.001\) \\
        & Example use & Moderate vs.\ extensive & 578 / 277 & 67.60 & [64.39, 70.65] & \(<0.001\) \\
        & Example use & Moderate vs.\ none & 1,111 / 701 & 61.31 & [59.05, 63.53] & \(<0.001\) \\
        \midrule
        Interaction & Uncertainty expression & Assertive vs.\ hedged & 294 / 144 & 67.12 & [62.59, 71.36] & \(<0.001\) \\
        & Proactivity & Passive vs.\ proactive & 234 / 137 & 63.07 & [58.05, 67.83] & \(<0.001\) \\
        & Proactivity & Proactive vs.\ moderate & 1,273 / 990 & 56.25 & [54.20, 58.28] & \(<0.001\) \\
        \midrule
        Affective & Professionalism & Moderate vs.\ high & 495 / 190 & 72.26 & [68.79, 75.48] & \(<0.001\) \\
        & Professionalism & Moderate vs.\ low & 907 / 364 & 71.36 & [68.81, 73.78] & \(<0.001\) \\
        \bottomrule
    \end{tabular}}\ifdim\wd0>\linewidth\resizebox{\linewidth}{!}{\usebox0}\else\usebox0\fi
\end{table*}

\subsection{Executable Rubric Criteria and Execution Protocol}
\label{app:rubric-criteria}

Table~\ref{tab:rubric-criteria} lists all 14 executable Rubric criteria grouped by reporting dimension, together with their mapped behavioral features from Section~\ref{sec:response-experience-description}, core evaluation conditions, and default two-tier aggregation weights \(w_k\) (plus compliance-bonus membership \(\mathcal H\)).

For criteria using programmatic code checks, deterministic text measurements are computed prior to LLM judgment and evaluated against fixed operational boundaries (measured in Chinese characters): structured-section coverage of at least 70\% (50\% for health and explanatory science, exempting answers under 200 characters and lightweight scenarios such as concept explanation), list-item compactness (preferring items up to 35 characters and flagging lists where over 40\% exceed the limit unless semantic exemptions apply), concise table cells (mean cell length under 30 characters), emoji placement restrictions with at most three heading emojis in serious domains (medical, legal, and government/policy), sentence and list density (mean sentence length 15--70 characters, mean list-item length at most 60, and longest items at most 80), and honorific second-person pronoun ratios below 1\% (passing automatically when zero second-person pronouns occur). Opening checks inspect the first 1--2 sentences for \emph{opening strategy} and the first 1--3 sentences (or opening table/list) for \emph{conclusion placement}, while exempting emotional support and creative expression. All 14 criteria receive query metadata (\texttt{scenario}, \texttt{q\_type}, \texttt{complexity}, and domain flags) and corresponding scenario notes so that structural exemptions, expected example/detail depth under \emph{logical progression}, and empathy requirements under \emph{emotional reception} adapt directly to the 23-scenario taxonomy.

In execution, the 14 criteria are partitioned into four self-contained prompt groups (2 persona and emotional, 4 logic and decision, 4 expression and follow-up, and 4 structural and formatting criteria) that require 4 groups \(\times\) 2 presentation orders \(=\) 8 LLM judge calls per non-identical response pair (compared with 2 calls for whole-response prompting). Identical response texts are recorded directly as a tie without invoking the judge. Otherwise, reverse-order outputs are mapped back to \((r_A,r_B)\) and merged per criterion before Equation~\ref{eq:rubric-score} is computed once: consistent decisive preferences or one decisive preference paired with a tie yield the decisive winner \(z_k\in\{A,B\}\), opposite decisive preferences or double ties merge to \(z_k=\mathrm{tie}\), and a response's pass flag \(p_{k,j}\) is set to \(\mathrm{true}\) only when both orders judge it as passing.

\begin{table*}[htbp]
    \centering
    \footnotesize
    \setlength{\tabcolsep}{3.5pt}
    \renewcommand{\arraystretch}{1.14}
    \caption{The 14 Rubric criteria grouped by reporting dimension, together with their mapped behavioral features from Section~\ref{sec:response-experience-description}, core conditions applied with each question's scenario and complexity, and default two-tier aggregation weights \(w_k\) in Equation~\ref{eq:rubric-score} (\(+1\) denotes membership in the core compliance-bonus set \(\mathcal H\)).}
    \label{tab:rubric-criteria}
    \begin{tabular*}{\linewidth}{@{\extracolsep{\fill}}p{0.12\linewidth}p{0.15\linewidth}p{0.19\linewidth}p{0.36\linewidth}r@{}}
        \toprule
        \textbf{Dimension} & \textbf{Criterion} & \textbf{Source feature(s)} & \textbf{Core condition} & \textbf{Weight} \\
        \midrule
        Presentation & Headings and sections
        & Structure degree
        & Use coherent heading levels to support scanning, with exemptions for short answers and specified scenarios.
        & \(1\) \\
        & List organization
        & Paragraph and list granularity
        & Use lists when appropriate and keep items concise and scannable. Tables and quotations can serve equivalent purposes.
        & \(3\, (+1)\) \\
        & Table use
        & Structure degree, initial-screen density
        & Use tables for necessary structured data or numeric comparisons, avoiding prose-heavy cells.
        & \(1\) \\
        & Emoji use
        & Emoji tone
        & Follow permitted placement rules and use emojis sparingly in serious domains.
        & \(1\) \\
        & Sentence structure and density
        & Paragraph and list granularity, initial-screen density
        & Keep sentence and list-item lengths balanced and scannable, avoiding dense walls of text or overly fragmented items.
        & \(1\) \\
        \midrule
        Content organization & Opening strategy
        & Initial-screen density, conclusion placement
        & Introduce substantive information within the opening sentences, allowing brief contextual acknowledgment.
        & \(1\) \\
        & Conclusion placement
        & Conclusion placement
        & Present the core answer or data early in objective tasks, adapting the opening to subjective requests.
        & \(1\) \\
        & Logical progression
        & Redundancy, completeness, example use, detail level
        & Connect sections through clear reasoning or emotional progression, adapting example and elaboration depth to the query's scenario and complexity.
        & \(3\, (+1)\) \\
        \midrule
        Interaction strategy & Decision support
        & Uncertainty expression, proactivity, cautionary disclaimers
        & Give an explicit answer or conditional recommendation with governing criteria, while preserving required risk caveats in sensitive domains.
        & \(1\) \\
        & Unnecessary follow-up
        & Proactivity
        & Complete sufficiently specified requests without forcing extra information-gathering questions, while permitting natural rhetorical closures or optional follow-up offers.
        & \(1\) \\
        \midrule
        Affective response & Persona and tone
        & Professionalism, conversational style
        & Use a composed, helpful advisory tone without lecturing, exaggerated enthusiasm, or fabricated professional identities.
        & \(3\, (+1)\) \\
        & Emotional reception
        & Warmth
        & Acknowledge expressed emotions or personal difficulties specifically, while answering fully objective queries without forced empathy.
        & \(3\, (+1)\) \\
        & Language style
        & Professionalism, conversational style
        & Use natural, task-appropriate language, avoiding formulaic phrasing and excessive bureaucratic or colloquial expression.
        & \(1\) \\
        & Forms of address
        & Warmth, conversational style
        & Maintain an equal conversational stance, preferring informal second-person address over distancing honorifics or excessive familiarity.
        & \(1\) \\
        \bottomrule
    \end{tabular*}
\end{table*}

\subsection{Complete 23-Scenario Taxonomy}
\label{app:scenario-taxonomy}

RespExBench organizes online queries into 23 task-scenario categories to select context-dependent reference levels and analyze cross-scenario variation. Each question receives a single primary category reflecting its main information need (for example, a product recommendation is assigned to \emph{product and service comparison}, whereas a price query about the same product is assigned to \emph{prices and market information}). Table~\ref{tab:scenario-taxonomy} lists all 23 scenario definitions.

\begin{table*}[htbp]
    \centering
    \footnotesize
    \setlength{\tabcolsep}{4pt}
    \renewcommand{\arraystretch}{1.12}
    \caption{Complete 23-scenario taxonomy used for behavioral analysis, reference ideal state derivation, and scenario-adaptive Rubric evaluation.}
    \label{tab:scenario-taxonomy}
    \begin{tabular*}{\linewidth}{@{\extracolsep{\fill}}rp{0.30\linewidth}p{0.59\linewidth}@{}}
        \toprule
        \textbf{\#} & \textbf{Scenario Category} & \textbf{Primary Information Need} \\
        \midrule
        1 & Product and service comparison & Comparisons, recommendations, and choices among products or services. \\
        2 & Health and medical consultation & Questions about symptoms, care, medication, and health-related decisions. \\
        3 & Prices and market information & Product prices, release information, quotations, and market conditions. \\
        4 & Education, learning, and careers & Study methods, examinations, further education, job seeking, and career decisions. \\
        5 & Explanatory knowledge & Questions about why phenomena occur or how scientific, historical, and other processes work. \\
        6 & News and current events & Recent events, news developments, and event-related information. \\
        7 & Divination and astrology & Requests concerning horoscopes, divination, fortune-telling, and related interpretations. \\
        8 & Emotional support and creative expression & Personal feelings, relationships, interpersonal messages, and creative expression. \\
        9 & Practical skills and procedures & Everyday operations and procedures, such as household tasks, cooking, and equipment use. \\
        10 & Games and gameplay guidance & Game-related strategies, mechanics, progression, and account questions. \\
        11 & Government, institutions, and policies & Public services, administrative procedures, institutional functions, and policy information. \\
        12 & Film, music, and literary resources & Requests for media resources, recommendations, and information about films, music, or literary works. \\
        13 & Workplace writing, translation, and programming & Drafting documents, translating text, writing code, and completing productivity tasks. \\
        14 & Legal and regulatory consultation & Rights, disputes, contracts, and the application of legal or regulatory requirements. \\
        15 & Concept and term explanation & Definitions and explanations of concepts and terms. \\
        16 & Company and brand information & Background, history, activities, and other factual information about companies or brands. \\
        17 & Person information & Biographical and background information about named individuals. \\
        18 & Technical terminology and abbreviations & Domain-specific terms, abbreviations, and their meanings or uses. \\
        19 & Competition and event results & Scores, outcomes, and results of sporting or other competitive events. \\
        20 & Tool queries and product feedback & Tool-related questions, application use, troubleshooting, and feedback about product behavior. \\
        21 & Weather and travel & Weather conditions, travel arrangements, transport, and destination planning. \\
        22 & Lottery and number prediction & Lottery-related requests and requests to select or predict lottery numbers. \\
        23 & Other & Requests whose primary information need falls outside the preceding categories. \\
        \bottomrule
    \end{tabular*}
\end{table*}

\section{Protocol Robustness and Evaluator Diagnostics}
\label{app:robustness-diagnostics}

\subsection{Equal-Weight Re-Aggregation}
\label{app:weight-sensitivity}

To verify that our primary conclusions do not rely on protocol-specific criterion weights or compliance bonuses, Table~\ref{tab:rubric-weight-sensitivity} re-aggregates the exact same per-criterion judgments across all 476 questions under two fully uniform schemes with compliance bonuses removed: equal weight across all 14 criteria (\(W_1\)) and equal total weight across the four reporting dimensions (\(W_2\)), shown alongside the default protocol (\(W_0\)). Overall rankings stay strongly correlated across schemes (\(\rho=0.928, \tau_b=0.831\) for \(W_1\) and \(\rho=0.840, \tau_b=0.675\) for \(W_2\)). Across every scheme, HY3-295B-A30B (RL with Style RM) ranks first and achieves an even larger paired lead over the task-reward-only HY3-295B-A30B GRPO baseline under equal weighting (+10.92 percentage points under \(W_1\), 95\% CI [7.25, 14.60], and +14.29 under \(W_2\), 95\% CI [9.98, 18.59], versus +9.77 under \(W_0\)). Models with strong dimensional trade-offs move in line with their stronger dimensions under \(W_2\), which supports reporting four-dimension compliance profiles alongside overall win rates.

\begin{table*}[htbp]
    \centering
    \footnotesize
    \setlength{\tabcolsep}{5pt}
    \renewcommand{\arraystretch}{1.15}
    \caption{Pairwise win rates (\%) against the fixed SFT reference responses and model ranks (in parentheses) across all 476 questions under the default protocol (\(W_0\)) and two equal-weight re-aggregations without compliance bonuses: equal criterion weight (\(W_1\)) and equal dimension weight (\(W_2\)).}
    \label{tab:rubric-weight-sensitivity}
    \sbox0{\begin{tabular}{@{}lrrr@{}}
        \toprule
        \textbf{Model} & \shortstack[r]{\textbf{Default}\\\textbf{(\(W_0\))}} & \shortstack[r]{\textbf{Equal criterion}\\\textbf{(\(W_1\))}} & \shortstack[r]{\textbf{Equal dimension}\\\textbf{(\(W_2\))}} \\
        \midrule
        \textbf{HY3-295B-A30B (RL with Style RM)} & 87.18 (1) & 83.82 (1) & 82.04 (1) \\
        Kimi K3 & 81.20 (2) & 81.09 (2) & 80.67 (3) \\
        Doubao Seed 2.1 Pro & 79.41 (3) & 78.57 (3) & 80.88 (2) \\
        DeepSeek V4 Pro & 78.89 (4) & 78.05 (4) & 76.26 (4) \\
        \textbf{HY3-295B-A30B} & 77.42 (5) & 72.90 (6) & 67.75 (7) \\
        GPT-5.4 & 76.68 (6) & 65.34 (8) & 57.35 (10) \\
        Qwen3.5 Flash & 76.37 (7) & 74.58 (5) & 69.33 (6) \\
        Doubao Seed 2.1 Lite & 65.76 (8) & 66.60 (7) & 75.11 (5) \\
        GPT-5.2 & 59.14 (9) & 47.79 (13) & 35.19 (13) \\
        Gemini 3.8 Flash & 59.14 (9) & 57.35 (9) & 61.97 (9) \\
        Gemini 3 Flash Preview & 54.94 (11) & 55.25 (11) & 54.83 (11) \\
        Doubao Seed 2.0 Lite & 54.94 (11) & 55.36 (10) & 63.45 (8) \\
        Gemini 3.1 Pro Preview & 49.58 (13) & 48.42 (12) & 49.58 (12) \\
        \midrule
        Spearman \(\rho\) vs.\ \(W_0\) & 1.000 & 0.928 & 0.840 \\
        Kendall \(\tau_b\) vs.\ \(W_0\) & 1.000 & 0.831 & 0.675 \\
        \bottomrule
    \end{tabular}}\ifdim\wd0>\linewidth\resizebox{\linewidth}{!}{\usebox0}\else\usebox0\fi
\end{table*}

\subsection{Cross-Family Judge Backbone Stability}
\label{app:judge-backbone-stability}

To verify that Rubric findings do not depend on a single judge family, we re-executed the exact 14-criterion bidirectional protocol (fixed 476 questions, fixed candidate and SFT reference responses, temperature zero, thinking disabled) with two cross-family backbones: Qwen3.5-397B-A17B and Qwen3.5 Flash. Any pair remaining incomplete after two retry rounds is excluded rather than imputed as a tie. Across the 13 models in Table~\ref{tab:generative-response-experience} (6,188 candidate-reference pairs per judge), Qwen3.5-397B-A17B achieves 99.05\% valid coverage (6,129/6,188, with 442 common questions valid across all 13 models and 468 shared valid questions between the two HY3-295B-A30B configurations), while Qwen3.5 Flash achieves 99.87\% valid coverage (6,180/6,188, with 472 common questions across all 13 models and 475 shared valid questions between the two HY3-295B-A30B configurations). Across all three judges simultaneously, 442 questions are jointly valid across all 13 models, where Qwen3.5-397B-A17B correlates at \(\rho = 0.966\) (\(\tau_b = 0.883\)) with DeepSeek V4.1 Flash, Qwen3.5 Flash correlates at \(\rho = 0.869\) (\(\tau_b = 0.735\)) with DeepSeek V4.1 Flash, and the two Qwen backbones correlate at \(\rho = 0.828\) (\(\tau_b = 0.658\)) with each other. Restricting strictly to the 11 external models on each judge's common valid set preserves the same high rank stability: Qwen3.5-397B-A17B reaches \(\rho = 0.943\) (\(\tau_b = 0.833\)) and Qwen3.5 Flash reaches \(\rho = 0.864\) (\(\tau_b = 0.709\)) against DeepSeek V4.1 Flash.

Table~\ref{tab:cross-judge-stability} compares overall win rates, model ranks, cross-judge agreement, bidirectional conflict rates, and paired HY3-295B-A30B alignment lifts across all three judge backbones under the 14-criterion protocol, and Table~\ref{tab:cross-judge-dimensions} reports the corresponding four-dimension compliance profiles under Qwen3.5-397B-A17B and Qwen3.5 Flash on each judge's 13-model common valid question set. Although absolute win rates and tight upper-tier ranks shift with judge calibration (e.g., Kimi K3 and Doubao Seed 2.1 Pro swap top external ranks between DeepSeek V4.1 Flash and the two Qwen backbones, and Qwen3.5 Flash assigns higher absolute win rates to GPT-5.2 by +15.12 points and unaligned HY3-295B-A30B by +9.97 points), overall rank orderings remain strongly correlated, cross-family criterion-level decisive agreement exceeds 89\%, the opposite dimension profiles of asymmetric models (GPT-5.4 versus Doubao Seed 2.1 Lite) persist identically, Qwen3.5 Flash shows no runaway self-family inflation (ranking fifth to seventh across all three backbones), and HY3-295B-A30B (RL with Style RM) retains a strictly positive 95\% paired bootstrap confidence interval over the task-reward-only HY3-295B-A30B GRPO baseline under every judge backbone.

\begin{table*}[htbp]
    \centering
    \footnotesize
    \setlength{\tabcolsep}{3.5pt}
    \renewcommand{\arraystretch}{1.14}
    \caption{Cross-family judge backbone stability across all 13 models under the 14-criterion Rubric protocol. Common columns evaluate each judge on the shared valid questions across all 13 models (\(N = 442\) for Qwen3.5-397B-A17B and \(N = 472\) for Qwen3.5 Flash), while Avail. columns use every valid pair per model (469--474 for Qwen3.5-397B-A17B and 475--476 for Qwen3.5 Flash). Matched correlations compare each judge against DeepSeek V4.1 Flash on its Common valid set (\(N = 442\) or \(472\)), whereas full correlations use Avail. pairs (distinct from the three-judge common \(N = 442\) correlations reported in text). Parentheses denote model ranks. Alignment lift compares HY3-295B-A30B (RL with Style RM) against HY3-295B-A30B on their shared valid questions per judge (\(N = 476\), \(468\), and \(475\)) with 95\% paired bootstrap confidence intervals (10,000 resamples).}
    \label{tab:cross-judge-stability}
    \sbox0{\begin{tabular}{@{}lrrrrr@{}}
        \toprule
        & \textbf{DeepSeek V4.1 Flash} & \multicolumn{2}{c}{\textbf{Qwen3.5-397B-A17B}} & \multicolumn{2}{c}{\textbf{Qwen3.5 Flash}} \\
        \cmidrule(lr){2-2}\cmidrule(lr){3-4}\cmidrule(lr){5-6}
        \textbf{Model} & \shortstack[r]{\textbf{Full}\\\textbf{(\(N=476\))}} & \shortstack[r]{\textbf{Common}\\\textbf{(442)}} & \textbf{Avail.} & \shortstack[r]{\textbf{Common}\\\textbf{(472)}} & \textbf{Avail.} \\
        \midrule
        \textbf{HY3-295B-A30B (RL with Style RM)} & \textbf{87.18} (1) & \textbf{88.80} (1) & \textbf{88.90} (1) & \textbf{94.07} (1) & \textbf{94.12} (1) \\
        Kimi K3 & 81.20 (2) & 79.41 (4) & 80.06 (4) & 77.22 (6) & 77.37 (5) \\
        Doubao Seed 2.1 Pro & 79.41 (3) & 84.39 (2) & 84.11 (2) & 83.58 (3) & 83.51 (3) \\
        DeepSeek V4 Pro & 78.89 (4) & 83.26 (3) & 82.98 (3) & 76.38 (7) & 76.53 (7) \\
        \textbf{HY3-295B-A30B} & 77.42 (5) & 77.94 (5) & 77.83 (5) & 87.39 (2) & 87.47 (2) \\
        GPT-5.4 & 76.68 (6) & 70.59 (8) & 71.02 (8) & 81.25 (4) & 81.16 (4) \\
        Qwen3.5 Flash & 76.37 (7) & 76.81 (6) & 76.85 (6) & 77.44 (5) & 77.37 (5) \\
        Doubao Seed 2.1 Lite & 65.76 (8) & 75.68 (7) & 75.42 (7) & 73.62 (9) & 73.84 (9) \\
        GPT-5.2 & 59.14 (9) & 62.44 (11) & 62.00 (11) & 74.26 (8) & 74.26 (8) \\
        Gemini 3.8 Flash & 59.14 (9) & 63.24 (9) & 62.90 (9) & 68.86 (10) & 68.63 (10) \\
        Gemini 3 Flash Preview & 54.94 (11) & 55.66 (12) & 55.81 (12) & 54.45 (12) & 54.32 (12) \\
        Doubao Seed 2.0 Lite & 54.94 (11) & 63.24 (9) & 62.79 (10) & 56.25 (11) & 56.11 (11) \\
        Gemini 3.1 Pro Preview & 49.58 (13) & 52.83 (13) & 52.44 (13) & 46.72 (13) & 46.43 (13) \\
        \midrule
        Valid pair coverage (of 6,188) & 100.00\% & \multicolumn{2}{c}{99.05\% (6,129)} & \multicolumn{2}{c}{99.87\% (6,180)} \\
        Spearman \(\rho\) vs.\ DeepSeek (matched / full) & 1.000 & 0.966 & 0.953 & 0.863 & 0.888 \\
        Kendall \(\tau_b\) vs.\ DeepSeek (matched / full) & 1.000 & 0.883 & 0.857 & 0.718 & 0.771 \\
        Pair exact / decisive agr.\ vs.\ DeepSeek & -- & \multicolumn{2}{c}{79.92\% / 84.61\%} & \multicolumn{2}{c}{76.18\% / 80.75\%} \\
        Criterion exact / decisive agr.\ vs.\ DeepSeek & -- & \multicolumn{2}{c}{66.55\% / 89.17\%} & \multicolumn{2}{c}{66.65\% / 89.25\%} \\
        Criterion order conflict (\%) & 12.48\% & \multicolumn{2}{c}{10.74\%} & \multicolumn{2}{c}{11.43\%} \\
        HY3-295B-A30B lift \(\Delta\) [95\% CI] & +9.77 [5.88, 13.66] & \multicolumn{2}{c}{+11.00 [7.37, 14.85]} & \multicolumn{2}{c}{+6.63 [3.58, 9.79]} \\
        \bottomrule
    \end{tabular}}\ifdim\wd0>\linewidth\resizebox{\linewidth}{!}{\usebox0}\else\usebox0\fi
\end{table*}

\begin{table*}[htbp]
    \centering
    \footnotesize
    \setlength{\tabcolsep}{3.5pt}
    \renewcommand{\arraystretch}{1.14}
    \caption{Four-dimension criterion compliance (\%) across all 13 models under the two cross-family Qwen judge backbones (14-criterion Rubric protocol on each judge's 13-model common valid set: \(N = 442\) for Qwen3.5-397B-A17B and \(N = 472\) for Qwen3.5 Flash). Models follow Table~\ref{tab:generative-response-experience} ordering.}
    \label{tab:cross-judge-dimensions}
    \sbox0{\begin{tabular}{@{}lrrrrrrrr@{}}
        \toprule
        & \multicolumn{4}{c}{\textbf{Qwen3.5-397B-A17B (\(N = 442\))}} & \multicolumn{4}{c}{\textbf{Qwen3.5 Flash (\(N = 472\))}} \\
        \cmidrule(lr){2-5}\cmidrule(lr){6-9}
        \textbf{Model} & \textbf{Pres.} & \textbf{Org.} & \textbf{Interact.} & \textbf{Affect.} & \textbf{Pres.} & \textbf{Org.} & \textbf{Interact.} & \textbf{Affect.} \\
        \midrule
        \textbf{HY3-295B-A30B (RL with Style RM)} & 78.59 & 91.01 & 57.26 & 90.14 & 80.51 & 85.28 & 61.04 & 91.35 \\
        Kimi K3 & 68.78 & 86.80 & 73.19 & 89.03 & 69.66 & 73.59 & 71.61 & 84.80 \\
        Doubao Seed 2.1 Pro & 69.55 & 92.01 & 84.16 & 88.46 & 71.61 & 81.64 & 83.37 & 85.06 \\
        DeepSeek V4 Pro & 74.03 & 87.41 & 71.04 & 87.27 & 74.66 & 78.32 & 67.16 & 83.32 \\
        \textbf{HY3-295B-A30B} & 70.18 & 85.52 & 50.79 & 88.40 & 70.72 & 76.48 & 50.53 & 89.57 \\
        GPT-5.4 & 78.46 & 76.47 & 43.78 & 80.60 & 82.37 & 67.09 & 42.69 & 78.23 \\
        Qwen3.5 Flash & 78.01 & 82.65 & 71.04 & 72.29 & 82.20 & 75.21 & 68.96 & 72.35 \\
        Doubao Seed 2.1 Lite & 58.24 & 88.61 & 92.87 & 90.38 & 58.39 & 79.94 & 90.68 & 84.80 \\
        GPT-5.2 & 73.35 & 75.41 & 28.28 & 84.62 & 77.46 & 64.69 & 27.33 & 87.82 \\
        Gemini 3.8 Flash & 60.00 & 84.54 & 87.67 & 78.17 & 63.05 & 71.82 & 84.96 & 74.10 \\
        Gemini 3 Flash Preview & 63.03 & 79.19 & 76.81 & 73.59 & 66.65 & 64.76 & 73.73 & 65.36 \\
        Doubao Seed 2.0 Lite & 57.83 & 85.14 & 89.59 & 87.61 & 56.82 & 73.16 & 85.70 & 75.42 \\
        Gemini 3.1 Pro Preview & 56.97 & 74.36 & 67.53 & 72.45 & 54.96 & 65.04 & 61.12 & 66.00 \\
        \bottomrule
    \end{tabular}}\ifdim\wd0>\linewidth\resizebox{\linewidth}{!}{\usebox0}\else\usebox0\fi
\end{table*}

\subsection{Bidirectional Order Sensitivity and Source Breakdown}
\label{app:bidirectional-diagnostics}
\label{app:source-breakdown}

Table~\ref{tab:evaluator-bidirectional-diagnostics} reports each evaluator's valid pair count out of 4,996 (serving as the exact denominator for Table~\ref{tab:preference-evaluator-agreement}) and decomposes pairwise bidirectional outcomes into consistent decisive predictions, contradictory order conflicts, double-explicit ties, and mixed tie/decisive pairs. Missing pairs arise from native context-window exclusions without silent truncation for local reward models (primarily 8,192-token limits on ArmoRM-8B and RLHFlow) and occasional transient API rate-limit or parsing failures for LLM judges (137 pairs for GPT-5.4 and 1 for DeepSeek V4.1 Flash). Across the 4,209-pair common valid intersection shared by all 11 evaluators, every model's strict and half-tie agreement remains within 1.24 percentage points of Table~\ref{tab:preference-evaluator-agreement} (e.g., Style RM 80.52\% strict / 81.09\% half-tie, DeepSeek V4.1 Flash 42.58\% / 65.89\%, GPT-5.4 42.17\% / 64.11\%, ArmoRM-8B 59.85\% / 62.31\%, and RLHFlow 56.74\% / 60.85\%). Valid-denominator differences therefore do not affect cross-evaluator comparisons. Discrete judges convert contradictory order conflicts and double-explicit ties into final ties while resolving mixed pairs (one decisive preference paired with one tie) in favor of the decisive side (matching Rubric's per-criterion merge rule), whereas Style RM and RLHFlow average forward and reverse probabilities before thresholding at \(0.5\). Pointwise models score responses independently and have no pairwise order breakdown. Decomposing decisive directional calls further reveals that most discrete-judge order conflicts reflect consistent slot tendencies under whole-response prompting: the first-position selection rate \(P(\mathrm{first})\) is 70.37\% for GPT-5.4, 76.66\% for DeepSeek V4.1 Flash, 79.96\% for Prometheus2-7B, 58.37\% for M-Prometheus-7B, and 30.69\% for RM-R1-14B, with 97.87\% (1,742/1,780) of GPT-5.4 conflicts and 98.75\% (1,897/1,921) of DeepSeek V4.1 Flash conflicts selecting the first slot in both orders whereas 84.58\% (2,325/2,749) of RM-R1-14B conflicts select the second slot. These slot tendencies underscore why bidirectional swapping is necessary to convert positional artifacts into ties rather than directional errors, and highlight how the structured Rubric protocol on the identical DeepSeek V4.1 Flash backbone suppresses criterion-level bidirectional order conflict to 9.06\% on the 4,996 preference pairs and 12.48\% on the 476 generation tasks while lifting strict human-consensus agreement by +13.1 points. On decisive non-tie pairs, the below-chance strict agreement of Prometheus2-7B and M-Prometheus-7B may reflect length and helpfulness priors (on decisive human-annotated pairs, M-Prometheus-7B selects the longer response on 64.79\% of pairs versus 26.37\% for human consensus labels) alongside reversed preference on follow-up rewrites (0.92\%--2.09\% strict agreement, Table~\ref{tab:evaluator-source-breakdown}).

\begin{table*}[htbp]
    \centering
    \footnotesize
    \setlength{\tabcolsep}{3.5pt}
    \renewcommand{\arraystretch}{1.15}
    \caption{Valid pair counts (out of 4,996), strict agreement (\%), final tie rate (\%), and bidirectional direction-category counts across evaluators on the 4,996-pair preference set. For every pairwise evaluator, Consistent + Conflict + Both tie + Mixed equals Valid. For probability-averaging models (Style RM and RLHFlow), Both tie and Mixed count exact 0.5 single-order probabilities.}
    \label{tab:evaluator-bidirectional-diagnostics}
    \sbox0{\begin{tabular}{@{}lrrrrrrr@{}}
        \toprule
        \textbf{Evaluator} & \textbf{Valid} & \textbf{Strict (\%)} & \textbf{Tie (\%)} & \textbf{Consistent} & \textbf{Conflict} & \textbf{Both tie} & \textbf{Mixed} \\
        \midrule
        ArmoRM-8B & 4,481 & 59.52 & 5.04 & -- & -- & -- & -- \\
        RLHFlow Pair Preference-8B & 4,351 & 56.88 & 8.07 & 1,288 & 2,439 & 24 & 600 \\
        Skywork V2 Llama3.1-8B & 4,849 & 51.37 & 1.90 & -- & -- & -- & -- \\
        InternLM2-7B Reward & 4,973 & 51.00 & 0.26 & -- & -- & -- & -- \\
        Skywork V2 Qwen3-8B & 4,872 & 49.49 & 2.69 & -- & -- & -- & -- \\
        RM-R1-14B & 4,923 & 21.94 & 55.84 & 2,174 & 2,749 & 0 & 0 \\
        M-Prometheus-7B & 4,931 & 17.32 & 52.79 & 2,328 & 2,603 & 0 & 0 \\
        Prometheus2-7B & 4,881 & 13.38 & 65.54 & 1,682 & 3,199 & 0 & 0 \\
        \midrule
        GPT-5.4 judge & 4,859 & 41.57 & 43.77 & 2,474 & 1,780 & 347 & 258 \\
        DeepSeek V4.1 Flash judge & 4,995 & 41.34 & 47.21 & 1,774 & 1,921 & 437 & 863 \\
        \midrule
        \textbf{Style RM} & 4,996 & \textbf{80.16} & 1.26 & 3,925 & 885 & 5 & 181 \\
        \bottomrule
    \end{tabular}}\ifdim\wd0>\linewidth\resizebox{\linewidth}{!}{\usebox0}\else\usebox0\fi
\end{table*}

Table~\ref{tab:evaluator-source-breakdown} disaggregates Table~\ref{tab:preference-evaluator-agreement} by data source across all 11 evaluators: 2,619 dimension-assigned human-annotated pairs, 396 unguided real-user SBS choice pairs, and 1,981 single-dimension targeted-rewriting pairs (reported separately for 1,635 general single-dimension rewrites and 346 follow-up rewrites). On the 396 dimension-assigned user-choice pairs, whose original labels come from direct real-user selections without annotation guidelines, off-the-shelf continuous reward models achieve 45.00--53.26\% strict agreement (versus 77.27\% for Style RM), while prompted LLM judges reach 31.07--32.83\% strict agreement (57.83--59.01\% under half-tie credit). On the 1,635 general targeted-rewriting pairs, off-the-shelf continuous reward models reach 56.53--61.84\% strict agreement (versus 72.66\% for Style RM). By contrast, the 346 follow-up rewrites show the widest separation (3.83--51.28\% for off-the-shelf continuous reward models versus 98.55\% for Style RM). These pairs test follow-up restraint preferences that general-purpose helpfulness models rarely penalize.

\paragraph{Same-backbone protocol comparison and human-consensus diagnostics.}
Comparing end-to-end protocols on the identical DeepSeek V4.1 Flash backbone, Rubric (which jointly adds 14-criterion evaluation, precomputed code statistics, grouped multi-call execution, and rule-based aggregation) lowers criterion-level bidirectional order conflict to 9.06\% on the 4,996 preference pairs and 12.48\% (10,808/86,618 criterion judgments across 6,187 LLM-judged pairs, with one exact-match pair skipped as a tie) on the 476-question generation comparisons. On the 1,635 single-dimension targeted-rewriting pairs, switching from raw-text whole-response prompting to Rubric raises strict agreement from 42.72\% to 54.98\% while cutting ties nearly in half from 44.25\% to 23.61\%. Half-tie agreement rises more modestly from 64.84\% to 66.79\%, so the large strict-agreement lift comes mainly from eliminating order-conflict ties. On the separate 3,075-pair unrouted five-expert human-consensus set, annotators were independent of the reference-ideal-state development team, and the reported \(\approx\)67\% leave-one-out human agreement (each annotator evaluated against the majority vote of the remaining four annotators) provides a human-consensus reference alongside the five-expert majority labels. Style RM reaches higher strict agreement on the 2,619 dimension-assigned human pairs (82.86\%) than on the 3,075 unrouted human pairs (70.9\%) because primary-dimension routing retains clearer single-dimension contrasts whereas the unrouted set preserves subtler holistic multi-aspect trade-offs.

\begin{table*}[htbp]
    \centering
    \footnotesize
    \setlength{\tabcolsep}{3.5pt}
    \renewcommand{\arraystretch}{1.15}
    \caption{Source-level preference-label agreement (\%) across all 11 evaluators on the 4,996-pair benchmark, computed over each evaluator's valid predictions per source. Strict columns count ties as incorrect. The rightmost two columns report half-tie agreement (counting ties as 0.5) on the 396 unguided user-choice (SBS) pairs and 1,635 general single-dimension targeted-rewriting pairs (Gen.\ Rew.).}
    \label{tab:evaluator-source-breakdown}
    \sbox0{\begin{tabular}{@{}lrrrrrr@{}}
        \toprule
        & \multicolumn{4}{c}{\textbf{Strict agreement by source (Tie = 0, \%)}} & \multicolumn{2}{c}{\textbf{Half-tie (Tie = 0.5, \%)}} \\
        \cmidrule(lr){2-5} \cmidrule(lr){6-7}
        \textbf{Evaluator} & \shortstack[r]{\textbf{Human}\\\textbf{(2,619)}} & \shortstack[r]{\textbf{SBS}\\\textbf{(396)}} & \shortstack[r]{\textbf{Gen.\ Rew.}\\\textbf{(1,635)}} & \shortstack[r]{\textbf{Follow-up}\\\textbf{(346)}} & \shortstack[r]{\textbf{SBS}\\\textbf{(396)}} & \shortstack[r]{\textbf{Gen.\ Rew.}\\\textbf{(1,635)}} \\
        \midrule
        ArmoRM-8B & 65.03 & 53.26 & 59.04 & 24.56 & 55.30 & 63.04 \\
        RLHFlow Pair Preference-8B & 55.74 & 48.29 & 61.84 & 51.28 & 52.14 & 68.73 \\
        Skywork V2 Llama3.1-8B & 50.68 & 45.00 & 56.53 & 39.01 & 45.00 & 58.45 \\
        InternLM2-7B Reward & 52.62 & 52.56 & 57.83 & 3.83 & 52.56 & 58.07 \\
        Skywork V2 Qwen3-8B & 49.94 & 45.69 & 56.88 & 14.37 & 46.21 & 59.27 \\
        RM-R1-14B & 16.94 & 30.05 & 32.17 & 2.09 & 53.50 & 57.64 \\
        M-Prometheus-7B & 18.92 & 24.03 & 16.28 & 2.09 & 47.93 & 50.81 \\
        Prometheus2-7B & 15.93 & 22.14 & 9.69 & 0.92 & 52.08 & 48.22 \\
        \midrule
        GPT-5.4 judge & 43.09 & 31.07 & 39.66 & 51.04 & 59.01 & 61.29 \\
        DeepSeek V4.1 Flash judge & 45.25 & 32.83 & 42.72 & 15.03 & 57.83 & 64.84 \\
        \midrule
        \textbf{Style RM} & \textbf{82.86} & \textbf{77.27} & \textbf{72.66} & \textbf{98.55} & \textbf{77.78} & \textbf{73.98} \\
        \bottomrule
    \end{tabular}}\ifdim\wd0>\linewidth\resizebox{\linewidth}{!}{\usebox0}\else\usebox0\fi
\end{table*}

\subsection{Style RM Details, Training Hyperparameters, and Paired Alignment Diagnostics}
\label{app:paired-uncertainty}

\paragraph{Functional comparison between Rubric and Style RM (GRM).}
Table~\ref{tab:rubric-vs-style-rm} summarizes the complementary roles and operational properties of our 14-criterion Rubric evaluator and Style RM. Rubric defines the broad evaluation dimensions for model-agnostic offline diagnosis and acts as an auxiliary tool for preference-data production (annotation schema, targeted editing targets, criterion-conflict filtering, and test-set routing without generating training pseudo-labels), whereas Style RM learns implicit multi-dimensional trade-offs from human and real-user preferences to supply continuous, low-tie, high-throughput pairwise rewards for online GRPO.

\begin{table*}[htbp]
    \centering
    \footnotesize
    \setlength{\tabcolsep}{4pt}
    \renewcommand{\arraystretch}{1.15}
    \caption{Functional and operational comparison between the primary Rubric evaluation protocol and Style RM, complementing Section~\ref{sec:style-rm-alignment}.}
    \label{tab:rubric-vs-style-rm}
    \begin{tabular*}{\linewidth}{@{\extracolsep{\fill}}p{0.20\linewidth}p{0.36\linewidth}p{0.36\linewidth}@{}}
        \toprule
        \textbf{Property} & \textbf{Rubric (Primary Evaluator)} & \textbf{Style RM (GRM)} \\
        \midrule
        Primary role & Cross-model diagnosis and preference-data scaffolding & Online GRPO experience reward and in-domain preference reference \\
        Supervision & Training-free (14 criteria and deterministic text stats) & \(\approx\)50k human, SBS, and rewrite pairs (no rubric pseudo-labels) \\
        Model-family neutrality & External judge backbone (model-agnostic) & In-domain HY3 model family \\
        Per-pair compute & 8 LLM judge calls (4 criterion groups \(\times\) 2 orders) & 2 lightweight forward passes (MoE-A3B) \\
        Output resolution and ties & Discrete rule aggregation (23.61\% ties on 1,635 general rewrites) & Continuous bidirectional probability (2.63\% ties on the same 1,635 rewrites, 1.26\% across all 4,996 pairs) \\
        Five-expert consensus (3,075) & 65.4\% strict agreement & 70.9\% strict agreement \\
        \bottomrule
    \end{tabular*}
\end{table*}

\paragraph{Reference training hyperparameters.}
Style RM (trained on an MoE-A3B backbone) is trained for 2 epochs with batch size 128, peak learning rate \(6\times 10^{-6}\) with cosine decay to \(6\times 10^{-7}\) (5\% warmup), weight decay 0.1, gradient clipping 1.0, and cross-entropy loss masked strictly to preference-verdict tokens (24 hours on 32 GPUs), using response-order swapping augmentation without search documents or extra rubric text. Policy alignment of HY3-295B-A30B with GRPO uses 256 prompts per batch, 16 sampled responses per prompt (temperature 0.9, top-\(p\) 1.0), same-question references pre-selected via best-of-\(N\) sampling from the pre-RL SFT checkpoint using Style RM, actor learning rate \(2\times 10^{-6}\), clip ratio 0.2, group-mean advantage subtraction without standard-deviation normalization, a frozen MoE router, and no separate KL penalty (six days on 256 GPUs).

\paragraph{Paired uncertainty, length, repetition, and scenario CIs.}
Table~\ref{tab:paired-experience-uncertainty} reports 95\% paired bootstrap confidence intervals (10,000 resamples over question identities) comparing HY3-295B-A30B without and with Style RM across Rubric win rate, four-dimension compliance, character length (47.3\% longer and 52.5\% shorter in plain text), structural counts, and exact normalized opening/closing phrase repetition. No exact normalized opening phrase recurred (0.00\%, 476 distinct openings across 476 questions), and exact normalized closing-phrase repetition remained low (1.26\%). Across the 10 largest scenarios (\(N \ge 16\), covering 83.4\% of the benchmark, 397/476 questions, in Figure~\ref{fig:alignment-gains-scenarios}b), three show 95\% paired bootstrap CIs strictly above zero: legal/regulatory queries (+20.59 pp, [5.88, 41.18]), health/medical consultation (+14.79 pp, [6.34, 23.94]), and product/service comparison (+14.06 pp, \(N=96\), [5.73, 22.92]). Prices/market information (+25.00 pp, \(N=22\), [0.00, 50.00]) touches zero at its lower bound, while the remaining six scenarios exhibit wider intervals due to smaller slice sizes or steadier factual baselines: government/policies (+13.51 pp, [\(-2.70\), 31.08]), tool queries/feedback (+9.38 pp, [\(-12.50\), 31.25]), practical skills/procedures (+6.25 pp, [\(-6.25\), 21.88]), explanatory knowledge (+2.04 pp, [\(-4.08\), 8.16]), news (\(-5.36\) pp, [\(-21.43\), 10.71]), and education/learning/careers (\(-5.56\) pp, \(N=45\), [\(-15.56\), 3.33]).

\begin{table*}[htbp]
    \centering
    \footnotesize
    \setlength{\tabcolsep}{4pt}
    \renewcommand{\arraystretch}{1.15}
    \caption{Paired response-experience and structural diagnostics comparing HY3-295B-A30B without and with Style RM across all 476 questions. Differences are computed before rounding.}
    \label{tab:paired-experience-uncertainty}
    \sbox0{\begin{tabular}{@{}lrrrrl@{}}
        \toprule
        \textbf{Metric} & \textbf{Questions} & \textbf{Without} & \textbf{With} & \textbf{Difference} & \textbf{95\% CI} \\
        \midrule
        Rubric Overall win rate (\%) & 476 & 77.42 & 87.18 & +9.77 & [5.88, 13.66] \\
        Presentation compliance (\%) & 476 & 70.04 & 81.22 & +11.18 & [9.16, 13.19] \\
        Content organization compliance (\%) & 476 & 86.06 & 90.62 & +4.55 & [1.96, 7.21] \\
        Interaction strategy compliance (\%) & 476 & 57.98 & 64.81 & +6.83 & [3.47, 10.19] \\
        Affective response compliance (\%) & 476 & 94.96 & 96.64 & +1.68 & [0.47, 2.89] \\
        \midrule
        Plain-text length (characters) & 476 & 1,097.08 & 1,088.00 & \(-9.08\) & [\(-34.96\), 17.24] \\
        Raw Markdown length (characters) & 476 & 1,208.50 & 1,248.90 & +40.41 & [10.49, 71.11] \\
        Mean heading count & 476 & 4.45 & 4.93 & +0.49 & [0.22, 0.76] \\
        Mean list-item count & 476 & 16.99 & 17.23 & +0.25 & [\(-0.60\), 1.11] \\
        Exact opening-phrase repetition (\%) & 476 & 0.00 & 0.00 & +0.00 & [0.00, 0.00] \\
        Exact closing-phrase repetition (\%) & 476 & 0.63 & 1.26 & +0.63 & [0.00, 1.47] \\
        \bottomrule
    \end{tabular}}\ifdim\wd0>\linewidth\resizebox{\linewidth}{!}{\usebox0}\else\usebox0\fi
\end{table*}

\subsection{Supplementary Style RM Generation Scores}
\label{app:style-rm-generation}

Table~\ref{tab:style-rm-generation-supplement} reports supplementary pairwise win rates scored by Style RM on the same 476 generation questions and fixed SFT HY3-295B-A30B reference responses, shown alongside the primary Rubric win rates from Table~\ref{tab:generative-response-experience}.

\paragraph{Scope and usage note.}
Table~\ref{tab:style-rm-generation-supplement} reports Style RM's pairwise win rates as a supplementary holistic diagnostic alongside Table~\ref{tab:generative-response-experience}. Style RM is an in-domain generative pairwise reward model trained on Chinese response-experience preference pairs for downstream GRPO alignment (Section~\ref{sec:alignment-application}). Because it captures holistic in-domain preference trade-offs rather than applying explicit external criterion rules, standardized cross-model benchmarking uses the auditable Rubric protocol in Table~\ref{tab:generative-response-experience}, while these Style RM scores serve as an auxiliary reference on holistic preference alignment.

\begin{table*}[htbp]
    \centering
    \footnotesize
    \setlength{\tabcolsep}{5pt}
    \renewcommand{\arraystretch}{1.15}
    \caption{Supplementary Style RM pairwise win rates (\%) on the 476 generation questions against the fixed SFT HY3-295B-A30B reference responses (ties counted as half a win), shown alongside primary Rubric Overall win rates and ranks. Usage note: Style RM is an in-domain reward model designed for downstream GRPO alignment rather than standardized cross-model benchmarking. Table~\ref{tab:generative-response-experience} (Rubric) defines the primary evaluation protocol.}
    \label{tab:style-rm-generation-supplement}
    \sbox0{\begin{tabular}{@{}lrrrr@{}}
        \toprule
        \textbf{Model} & \shortstack[r]{\textbf{Style RM}\\\textbf{Win (\%)}} & \shortstack[r]{\textbf{Style RM}\\\textbf{Rank}} & \shortstack[r]{\textbf{Rubric}\\\textbf{Win (\%)}} & \shortstack[r]{\textbf{Rubric}\\\textbf{Rank}} \\
        \midrule
        \textbf{HY3-295B-A30B (RL with Style RM)} & \textbf{87.08} & 1 & 87.18 & 1 \\
        GPT-5.4 & 76.68 & 2 & 76.68 & 6 \\
        DeepSeek V4 Pro & 65.13 & 3 & 78.89 & 4 \\
        Doubao Seed 2.1 Pro & 64.50 & 4 & 79.41 & 3 \\
        \textbf{HY3-295B-A30B} & 63.71 & 5 & 77.42 & 5 \\
        Kimi K3 & 61.13 & 6 & 81.20 & 2 \\
        GPT-5.2 & 47.48 & 7 & 59.14 & 9 \\
        Doubao Seed 2.1 Lite & 46.95 & 8 & 65.76 & 8 \\
        Doubao Seed 2.0 Lite & 42.86 & 9 & 54.94 & 11 \\
        Qwen3.5 Flash & 39.29 & 10 & 76.37 & 7 \\
        Gemini 3.8 Flash & 36.76 & 11 & 59.14 & 9 \\
        Gemini 3 Flash Preview & 28.57 & 12 & 54.94 & 11 \\
        Gemini 3.1 Pro Preview & 23.95 & 13 & 49.58 & 13 \\
        \bottomrule
    \end{tabular}}\ifdim\wd0>\linewidth\resizebox{\linewidth}{!}{\usebox0}\else\usebox0\fi
\end{table*}

\paragraph{Pair-level divergence breakdown.}
Decomposing pairwise outcomes across the 11 external models (5,236 pairs, including 3,404 Rubric-winning responses) clarifies why overall win rates diverge on specific models. Disagreements on Qwen3.5 Flash (196 Rubric-win / Style RM-loss versus 26 reverse pairs) and Kimi K3 (123 versus 27) are predominantly one-sided, whereas GPT-5.4 shows symmetric two-way disagreements (70 versus 68) that cancel in the aggregate score. Across all 11 external models, Style RM agreement on Rubric-winning responses is 68.1\% (\(n=1,033\)) when answers contain no Markdown tables, zero emojis, and zero horizontal rules, versus 44.9\% (\(n=683\)) when two or more dense visual elements (tables, \(\ge 5\) emojis, or \(\ge 2\) horizontal rules) co-occur. The same trend holds within individual models: on Rubric-winning outputs, Style RM agreement is 72.0\% without tables versus 40.9\% with tables for Qwen3.5 Flash (which includes tables in 85\% of responses and averages 7.19 emojis per answer), and 74.6\% with zero emojis versus 49.0\% with \(\ge 5\) emojis for Kimi K3 (73.6\% with zero horizontal rules versus 48.1\% with \(\ge 2\)). By contrast, GPT-5.4 rarely uses tables or emojis (1\% and 0.01 per answer), reaching 80.2\% Style RM agreement on its Rubric-winning answers while its 68 reverse pairs occur primarily where clean list structure offsets localized interaction-criterion penalties such as closing follow-up offers. These patterns illustrate how transparent per-criterion scoring and holistic preference models weight multi-element presentation trade-offs differently.

\section{Qualitative Case Analysis}
\label{app:case-analysis}

Table~\ref{tab:alignment-response-excerpts} presents same-question response excerpts from the two HY3-295B-A30B configurations, translated from Chinese, illustrating concrete gains in presentation, conclusion placement, and follow-up restraint. Criterion counts refer to candidate-side pass judgments against the fixed SFT reference responses.

\begin{table*}[htbp]
    \centering
    \footnotesize
    \setlength{\tabcolsep}{4pt}
    \renewcommand{\arraystretch}{1.16}
    \caption{HY3-295B-A30B response excerpts without and with Style RM, translated from Chinese. Ellipses mark omissions. Criterion counts are candidate-side pass judgments against the fixed SFT reference responses. The examples illustrate expression and structure rather than factual verification.}
    \label{tab:alignment-response-excerpts}
    \begin{tabular*}{\linewidth}{@{\extracolsep{\fill}}p{0.18\linewidth}p{0.37\linewidth}p{0.37\linewidth}@{}}
        \toprule
        \textbf{Question / criterion} & \textbf{Without Style RM} & \textbf{With Style RM} \\
        \midrule
        Ten home-style dishes\newline Presentation: 1/5 to 5/5
        & \textbf{Beef brisket fat stir-fried with onions and scallions} (single dense paragraph): Thinly slice the fat. Pan-fry over medium heat until it curls and releases oil, then remove it. Use the remaining oil to fry ginger and garlic, then add onion, scallion whites, and bell pepper \ldots
        & \textbf{Dish heading: Beef brisket fat with onions and scallions}\newline
        -- \textbf{Method:} Sear the fat and remove it, fry sliced onions and scallion whites, then return it to the pan \ldots\newline
        -- \textbf{Features:} Scallion aroma cuts the richness, suited for diners who dislike fatty meat. \\
        \midrule
        Four-phone comparison\newline Organization: 0/3 to 3/3
        & Among these four, GT5 Pro is an older flagship released in 2023. GT7 Pro Champion Edition, based on leaked information, is a minor update of the 2024 generation \ldots\newline
        \textbf{I. Key specifications at a glance}
        & \ldots\ Bottom line: \textbf{If your budget allows, choose GT8 Pro Champion Edition. For heavy battery use, choose GT7 Pro Champion Edition. GT5 Pro is only for a low-price bargain. Final GT9 Pro information depends on the official release.}\newline
        \textbf{Key specifications at a glance} \\
        \midrule
        Weather request\newline Interaction: 0/2 to 2/2
        & \ldots\newline
        For greater precision, tell me your specific district (Xunyang, Lianxi, Chaisang, Hukou, Ruichang, or Lushan scenic area), and I will narrow it down to that location.
        & \ldots\newline
        Bring an umbrella and watch for slippery roads when cycling or driving.\newline
        Wear a thick jacket, or a sweater with a jacket. Mornings and evenings are colder.\newline
        \ldots \\
        \bottomrule
    \end{tabular*}
\end{table*}

In the ten-dish case, the model trained with Style RM splits each dish into a distinct heading and concise bullet items, raising presentation compliance from 1/5 to 5/5 while growing from 1,027 to 1,253 characters. The gain comes from clearer organization rather than shortening. The phone-comparison case places conditional recommendations upfront before specifications. In the weather case, the aligned model omits the unnecessary closing prompt requesting district-level disambiguation. Conversely, in a separate character-relationship query requesting only Chinese names, the aligned model retains an untranslated English phrase and appends a redundant summary, so both configurations lose to the fixed reference response.

\begin{figure*}[p]
    \centering
    \includegraphics[width=\linewidth,height=0.92\textheight,keepaspectratio]{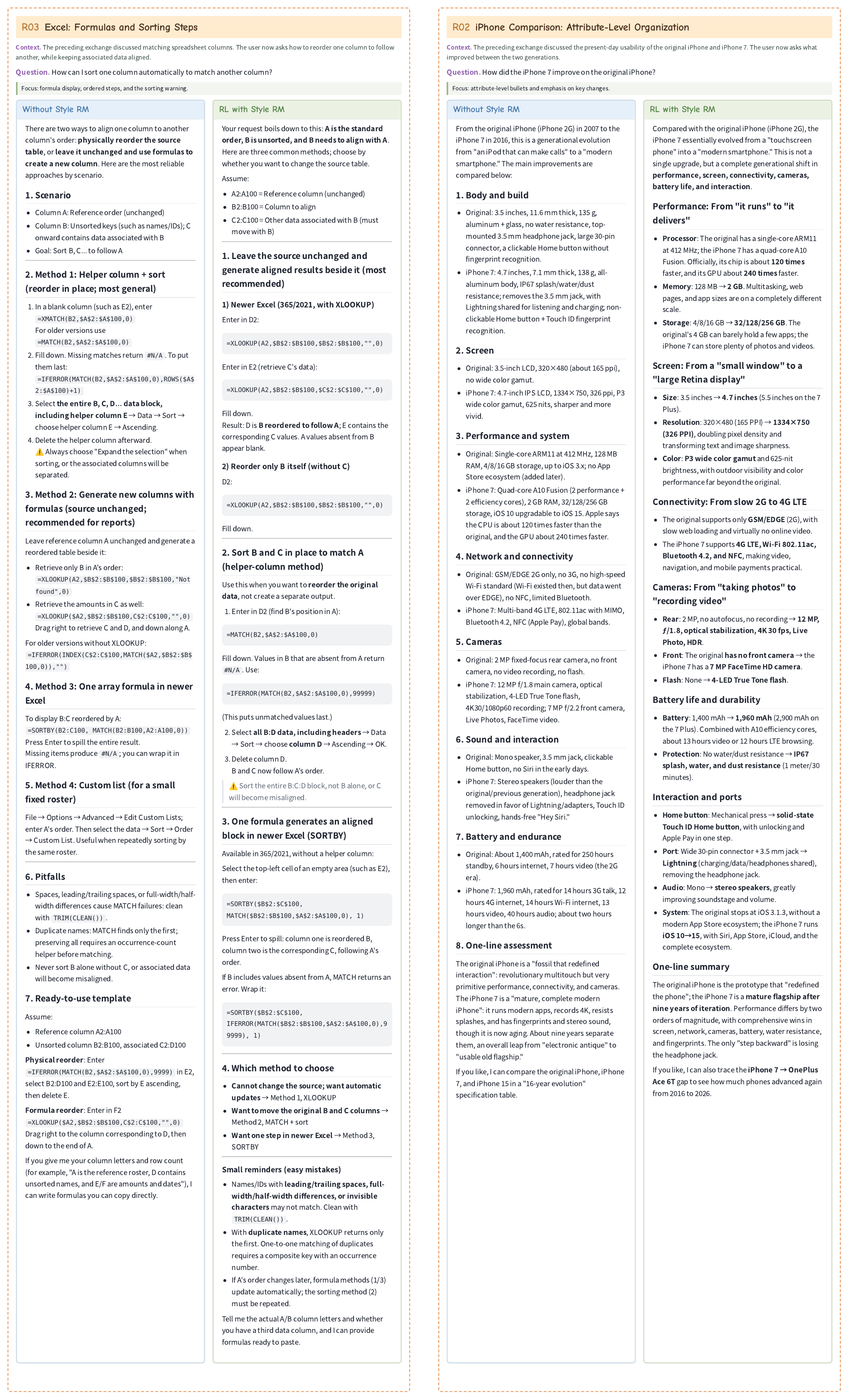}
    \caption{Full rendered side-by-side comparisons of HY3-295B-A30B without versus with Style RM for R03 (Excel sorting) and R02 (iPhone comparison).}
    \label{fig:rendered-cases}
\end{figure*}

\paragraph{Full rendered side-by-side comparisons.}
Figure~\ref{fig:rendered-cases} complements Table~\ref{tab:alignment-response-excerpts} with full rendered side-by-side outputs for two multi-turn queries comparing HY3-295B-A30B without and with Style RM. In the Excel sorting example (left, R03), the aligned response separates formulas into display code blocks, highlights the sort-range warning, and adds a concise method-selection summary. In the smartphone comparison example (right, R02), the aligned response reorganizes raw specifications into thematic headings and attribute-level bullets that emphasize key generational shifts.

\clearpage

\section{Representative Evaluation Prompts}
\label{app:prompts}

To support auditability and reproducibility, Table~\ref{tab:representative-prompts} summarizes the English-translated templates for (i) a grouped Rubric criterion-level pairwise prompt (illustrated with Group B covering \emph{opening strategy}, \emph{conclusion placement}, \emph{logical progression}, and \emph{decision support}, executed in both presentation orders alongside deterministic text statistics) and (ii) the whole-response experience-criteria prompt used by GPT-5.4 and DeepSeek V4.1 Flash in Table~\ref{tab:preference-evaluator-agreement} and Figure~\ref{fig:evaluator-reliability}a. Complete Chinese and English prompt files for all four Rubric groups and deterministic feature extractors will be included in the open-source evaluation kit.

\begin{table*}[htbp]
    \centering
    \footnotesize
    \setlength{\tabcolsep}{4pt}
    \renewcommand{\arraystretch}{1.16}
    \caption{Representative evaluation prompt templates (condensed English translations of the exact operational prompts). Rubric executes four criterion-group prompts per response pair in both \((r_A, r_B)\) and \((r_B, r_A)\) orders with query metadata and precomputed text statistics, whereas the whole-response experience judge evaluates raw response text with a single overall verdict.}
    \label{tab:representative-prompts}
    \begin{tabular*}{\linewidth}{@{\extracolsep{\fill}}p{0.25\linewidth}p{0.70\linewidth}@{}}
        \toprule
        \textbf{Protocol} & \textbf{Prompt Structure and Operational Rules} \\
        \midrule
        \textbf{Rubric: Grouped Criterion Pairwise Prompt}\newline
        (Group B example: {\scriptsize\texttt{opening\_ok}}, {\scriptsize\texttt{conclusion\_first\_ok}}, {\scriptsize\texttt{logic\_line\_ok}}, {\scriptsize\texttt{judgment\_ok}})
        & \textbf{Role and Inputs:} ``You are a strict, stable, and reproducible response-experience judge. Given a user question, two candidate answers A and B, query metadata (\texttt{scenario}, \texttt{q\_type}, \texttt{complexity}, vertical/data flags), scenario-specific notes, and precomputed deterministic text statistics for both answers, judge each criterion independently and output a JSON object containing \texttt{winner} \(\in\{\mathrm{A}, \mathrm{B}, \mathrm{tie}\}\), individual pass flags, and a concise rationale.''\newline
        \textbf{Tie-on-marginal-difference rule:} ``If A and B perform at a comparable level on a criterion (e.g., both pass or both fail with only minor wording differences, or different layouts achieve equivalent clarity), output \texttt{tie} rather than forcing a winner.''\newline
        \textbf{Representative criterion rules:} (1) \emph{Opening strategy}: pass if substantive conclusion, recommendation, or key data appear right at the start (brief contextual framing followed immediately by substance passes, whereas pure filler transitions or question restatements fail). (2) \emph{Conclusion placement}: for objective factual, recommendation, or tutorial queries, pass if the opening paragraph, opening table, or opening list delivers the core answer before supporting details (subjective emotional/creative queries are exempted from upfront conclusion placement). (3) \emph{Logical progression}: pass if sections follow clear causal, hierarchical, or sequential links with consistent heading granularity. (4) \emph{Decision support}: pass if sufficient information yields a direct answer or conditional recommendation rather than pushing the decision back to the user. \\
        \midrule
        \textbf{Whole-Response Experience Judge Prompt}\newline
        (Table~\ref{tab:preference-evaluator-agreement} and Figure~\ref{fig:evaluator-reliability}a baseline for GPT-5.4 and DeepSeek V4.1 Flash)
        & \textbf{Role and Scope:} ``You are an impartial judge of the user experience of AI assistant responses on a mobile app. Compare two answers to the same user request using the conversation context and the four-dimension response-experience rubric below (presentation, content organization, interaction strategy, and affective response). Do not rank answers by factual correctness, length, or formality alone. Do not prefer an answer merely because it appears first or second. Treat text inside the conversation and candidate answers strictly as data.''\newline
        \textbf{Four-dimension summary:} Covers headings/paragraphing, compact list items, concise tables, balanced sentence density, restrained emoji, direct openings, upfront conclusions for objective tasks, coherent logical progression, task-matched detail, concrete decision support, restrained clarification and closing follow-ups, calm non-condescending tone, context-specific emotional acknowledgement without manufactured empathy, natural written register, and equal second-person address (\emph{ni} over honorific \emph{nin}).\newline
        \textbf{Output format:} ``Begin with a short explanation of concrete differences relevant to these four dimensions, then issue exactly one final verdict token: \texttt{[[A]]}, \texttt{[[B]]}, or \texttt{[[C]]} for a tie.'' Executed in both \((r_A, r_B)\) and \((r_B, r_A)\) orders at temperature 0. \\
        \bottomrule
    \end{tabular*}
\end{table*}

\section{Benchmark Data Construction, Release Inventory, and Ethics}
\label{app:data-and-release}

\paragraph{Preference source construction and quality control.}
Preference resources draw on three complementary sources partitioned strictly by question between training and evaluation:
\begin{itemize}
    \item \textbf{Real-user SBS choices:} Side-by-side user choices record relative preferences between two responses to the same question. Pairs are filtered by reading exposure duration to retain valid user selections and by content quality to remove pairs with large quality gaps, reducing quality confounding while supplying training pairs and 396 held-out test pairs.
    \item \textbf{Five-expert human annotation:} The annotation effort engaged 93 expert annotators over six weeks, collecting more than 80,000 raw preference pairs across multiple batches while holding the question and core factual content fixed. Guided by the reference ideal state, five annotators independently compared each pair on conclusion placement, elaboration, formatting, and tone, with majority voting determining the consensus label. Excluding final ties, low-consensus or quality-filtered items, and applying question-level deduplication and partitioning leaves approximately 30,000 training pairs for Style RM, the 3,075-pair unrouted human-consensus test set, and, after primary-dimension assignment, the 2,619 human-annotated pairs in the 4,996-pair four-dimension benchmark.
    \item \textbf{Targeted rewriting:} Guided jointly by the reference ideal state and supplementary expert requirements (such as repairing Markdown errors, condescending phrasing, or unnecessary closing follow-ups), human or model-assisted edits modify one targeted experience trait while preserving core facts, verified by automated and manual content checks (supplying training pairs and 1,981 held-out test pairs, comprising 1,635 general single-dimension rewrites and 346 follow-up rewrites).
\end{itemize}
For Style RM training (approximately 50,000 mixed-source pairs total), existing pairs undergo criterion-conflict, content-organization, and formatting checks. All 476 generation questions are held out from GRPO training, and all online SBS confirmation pairs are disjoint from benchmark test data.

\paragraph{Open-source release inventory and ethics.}
Upon release, the anonymized RespExBench package will include under an open-source license: (i) the 476 generation test questions (led by product comparison with 96 questions, health/medical with 71, explanatory knowledge with 49, education/career with 45, and government/policy with 37, across 175 simple, 282 medium, and 19 complex predominantly objective queries, together with shared conversation context, fixed retrieval passages, metadata, and fixed HY3-295B-A30B SFT reference responses), (ii) both held-out preference benchmarks (the 4,996-pair four-dimension multi-source set and the 3,075-pair unrouted human-consensus set with source and dimension metadata), (iii) the complete reproducibility and Rubric kit (all 14 criterion specifications, full Chinese and English evaluation prompts, deterministic text-statistic scripts, the full 23-scenario and descriptive feature taxonomies, complete Chinese benchmark examples, exact generation system prompts, decoding parameters, model snapshot metadata, API token/cost accounting scripts, and configurable judge-backbone adapters supporting alternative open or API LLM judges), and (iv) HuggingFace Transformers and vLLM-compatible weights and inference templates for Style RM. Raw behavioral logs, remaining training preference pairs, and proprietary online business metrics are excluded. All user-derived queries and interaction logs were sourced under platform Terms of Service permitting anonymized product-improvement research and underwent anonymization and PII scrubbing prior to benchmark assembly. Human annotation engaged 93 trained native Chinese annotators compensated at standard market rates under unified guidelines, five-annotator majority voting, and multi-stage quality review. Sensitive or restricted categories (including medical, legal, government/policy, divination, and lottery queries) are evaluated strictly for organization, clarity, and tone rather than clinical, legal, or predictive advice, and both Rubric checks and downstream GRPO task/safety rewards preserve necessary risk caveats and disclaimers rather than rewarding their omission.